%% file: main.tex
\documentclass[11pt]{article}

\usepackage[preprint]{acl}

\usepackage{times}
\usepackage{latexsym}
\usepackage[T1]{fontenc}
\usepackage[utf8]{inputenc}
\usepackage{microtype}
\usepackage{inconsolata}
\usepackage{graphicx}

\usepackage{amsmath,amssymb,mathtools}
\usepackage{booktabs}
\usepackage{placeins}

\input{macros}

\title{SignDiT: Hand-Faithful Pose-Guided Video Generation for Sign Language}

\author{%
Zhewen He\textsuperscript{1} \quad
Junyi Hu\textsuperscript{1} \quad
Haomian Huang\textsuperscript{1} \quad
Zhenhua Li\textsuperscript{2} \quad
Yi Fang\textsuperscript{1,2}\thanks{\,Corresponding author.} \\
\textsuperscript{1}New York University Abu Dhabi \qquad
\textsuperscript{2}ChatSign Technology}

\begin{document}
\maketitle

\input{sections/00_abstract}
\input{sections/00_teaser}
\input{sections/01_introduction}
\input{sections/02_related_work}
\input{sections/03_method}
\input{sections/04_experiments}
\input{sections/05_conclusion}
\FloatBarrier %

\input{sections/06_limitations}
\input{sections/07_ethics}

\bibliography{references}

\appendix
\input{sections/appendix}
\input{sections/appendix_additional}
\input{sections/appendix_statements}

\end{document}

%% file: macros.tex
\newcommand{\methodname}{\textsc{SignDiT}}
\newcommand{\stageonefvd}{301}
\newcommand{\stageonepck}{0.50}
\newcommand{\stageonebleu}{10.03}
\newcommand{\finalphoenixbleu}{27.64}
\newcommand{\finalhowtwobleu}{11.45}
\newcommand{\finalcslbleu}{27.13}

%% file: sections/00_abstract.tex
\begin{abstract}
Pose-guided video generation can produce plausible human motion while
corrupting the small hand articulations that determine meaning in sign
language. We introduce \methodname{}, a pose-to-video renderer for sign
language that is trained in two stages. Stage~1 gives 2D keypoints and
projection-ambiguous 3D cues (surface orientation, relative depth, and
occlusion order) separate conditioning paths, and weights both with a
reliability field over body parts and time. Stage~2, Sign-DPO, edits one
phonological factor at a time to construct counterfactual preference pairs and
applies the preference loss only to the edited region and frames. On How2Sign,
CSL-Daily, and Phoenix, \methodname{} is best on 15 of 18 reconstruction,
realism, and identity measures. On How2Sign, it is also best on all six hand
measures computed with evaluators independent of its conditioning. Its
back-translation BLEU-4 exceeds the strongest generated baseline by 3.22--3.79
points and comes within 1.83 points of real video. In a blinded study, eight
native ASL signers preferred it to each baseline in 76--94\% of comparisons.
Without retraining, the same renderer accepts poses generated from text,
reaching 7.82 BLEU-4 against 6.41--8.23 for baselines driven by real video.
\end{abstract}

%% file: sections/00_teaser.tex
\begin{figure*}[t]
  \centering
  \includegraphics[width=\linewidth]{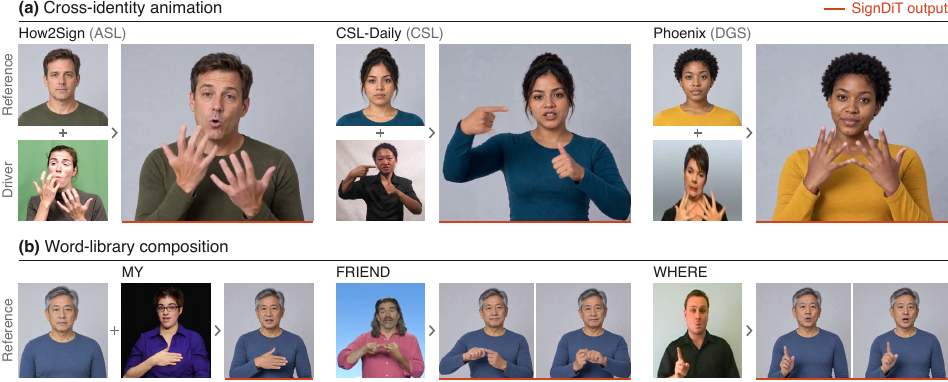}
  \caption{Capabilities of \methodname{}. \textbf{Top:} Cross-identity sign
  animation on How2Sign, CSL-Daily, and Phoenix. \textbf{Bottom:}
  Word-library composition of \textsc{my friend where}, rendered
  continuously with one reference identity.}
  \label{fig:teaser}
\end{figure*}

%% file: sections/01_introduction.tex
\section{Introduction}
\label{sec:introduction}

Generating a signer from a reference image and driving motion is unusually
unforgiving: a bent finger or reversed palm that is a local defect in generic
animation can change a sign's lexical identity. Photorealism and temporal
smoothness are therefore insufficient without preserving contrasts in
handshape, location, movement, orientation, and non-manual markers
\citep{brentari1999,sandler2006}.

Modern video diffusion models condition image-to-video backbones on 2D
keypoints, rendered bodies, or both
\citep{animateanyone2024,magicanimate2024,champ2024}. Yet a hand occupies only
a few latent tokens after spatial compression despite its many articulated
degrees of freedom \citep{wananimate2025}; skeletons and rendered bodies
both describe projected position and outline, with no dedicated channel for
orientation, depth, or occlusion order.
Moreover, reconstruction losses do not distinguish a correct sign from a
visually plausible minimal pair \citep{ventura2020everybody,signingatscale2022}.

We address the rendering step of sign-content production: turning a pose
sequence into a video of a chosen signer. This step runs offline and has three
direct uses: anonymizing the signers of a corpus
(Table~\ref{tab:main_fidelity}b), re-rendering legacy low-resolution recordings
such as Phoenix (Appendix~\ref{app:release}), and composing sentences from a
library of signs (Table~\ref{tab:stitching_main}). The poses can come from a
video, a sign library, or a text-to-pose model (Section~\ref{sec:applications}).

\methodname{} treats pose conditioning as three decisions: \emph{what} each
source provides, \emph{when and where} it is reliable, and \emph{which}
deviations alter meaning (Figure~\ref{fig:architecture}). In Stage~1, a 2D path
carries image-plane keypoints, while a second path gives dedicated channels to
the relative depth, surface normals, and occlusion order of a 3D body fit. A
reliability field weights both paths over body parts and video time. Stage~2,
Sign-DPO, changes one phonological factor (handshape, location, movement, or
orientation) while holding the remaining motion fixed, and applies the
preference loss only where the two videos were made to differ. A training-time
recognizer filters ambiguous pairs; separate models evaluate the final videos.

Our contributions are:
\begin{itemize}
  \item We separate image-plane pose from depth, orientation, and occlusion in
  a projection-complementary dual-path representation, compared against
  2D-only, full-render, and additive multi-cue alternatives.
  \item A part-conditioned continuous reliability field uses estimator
  diagnostics to modulate both sources and improves over framewise and ungated
  controls.
  \item Sign-DPO uses one phonological intervention to define the hard negative,
  preference factor, and spatiotemporal credit mask, aligning optimization with
  minimal-pair semantics.
  \item Evaluation spans visual fidelity, hand metrics with evaluators
  independent of our conditioning, back-translation, minimal-pair tests, and a
  blinded study with native signers.
\end{itemize}

%% file: sections/02_related_work.tex
\section{Related Work}
\label{sec:related_work}

\paragraph{Sign-language video generation.}
Sign-language production is sensitive to articulation errors because
handshape, location, movement, orientation, and non-manual markers carry
linguistic contrast \citep{brentari1999,sandler2006,how2sign2021}. Earlier
systems combined text-to-pose and adversarial rendering, exposed the hand-detail
limits of 2D transfer, scaled dictionary-based co-articulation, and fused pose
with warped appearance features
\citep{text2sign2020,ventura2020everybody,signingatscale2022,pgmm2024}. Diffusion methods
add skeletal or multimodal sign conditions \citep{signdiff2023,signgen2024},
compress fine-grained pose and 3D hands into tokens \citep{signvip2025}, or
factorize and locally adapt pose transfer \citep{signmimic2026,signrefine2026}.
\methodname{} instead separates image-plane evidence from
projection-ambiguous 3D cues and uses phonological contrast for alignment.

\paragraph{Sign language in NLP and evaluation.}
Signed languages are natural languages within the scope of NLP
\citep{yin2021signednlp}. Glosses record them only partially
\citep{muller2023glosses}: we use glosses to index signs and
preference pairs, and score meaning against full-sentence references. Deaf-led work
calls for Deaf leadership in this research \citep{desai2024systemic}. Semantic
evaluation needs language-matched models such as CV-SLT \citep{cvslt2024},
SpaMo \citep{spamo2025}, and Uni-Sign \citep{unisign2025}; related systems use
multimodal experts or long-context reconstruction
\citep{signbindllm2026,boostslt2026}.

\paragraph{Pose-guided human animation.}
Pose-guided animation combines landmarks with denser appearance or geometry:
reference and pose attention \citep{animateanyone2024,magicanimate2024},
skeleton plus SMPL-derived maps \citep{champ2024}, confidence-aware guidance
\citep{mimicmotion2024}, or motion fields from sparse keypoints
\citep{dispose2024}. DiT systems minimally adapt strong video priors
\citep{realisdance2025}, align skeleton and face features
\citep{wananimate2025}, or learn unified 3D-consistent pose and driving latents
\citep{scail2025,scail22026}. Rather than augmenting or unifying overlapping
controls, our projection-fiber view assigns projected motion and complementary
3D information to distinct paths before injection.

\paragraph{Reliability-aware conditioning and implicit fields.}
Pose reliability varies across articulators and time. MimicMotion exposes
confidence to the generator \citep{mimicmotion2024}, while SIREN provides a
continuous coordinate representation through periodic activations
\citep{siren2020}. We represent reliability as a part- and time-conditioned
field applied to the complementary paths and evaluate its temporal behavior.

\paragraph{Preference optimization for video diffusion.}
DPO learns from pairwise preferences without a reward model \citep{dpo2023},
and Diffusion-DPO adapts it to diffusion likelihood bounds
\citep{diffusiondpo2023}. Video variants align pairs or localize supervision
over time and space \citep{densedpo2025,localdpo2026}; human-animation methods
focus alignment on hands or synthetic detail failures
\citep{ipa2026,scail22026}. Sign-DPO instead derives the counterfactual and its
spatiotemporal support from one phonological perturbation, factorizes
supervision by linguistic parameter, and records verifier-equivalent pairs as
ties. Its intervention mask also limits the likelihood displacement associated
with highly similar pairs \citep{razin2024} to the distinguishing region.

%% file: sections/03_method.tex
\section{Method}
\label{sec:method}

\subsection{Problem setup and overview}
\label{sec:method_overview}

Given reference image $I^{\mathrm{ref}}$, neutral prompt $q$, and an $F$-frame
driver, we generate $Y=(Y_1,\ldots,Y_F)$ while preserving reference appearance
and linguistic motion. Let $\tau_f=(f-1)/(F-1)$ be video time and $t$ diffusion
time; $\Pi$, $\pi$, and $a$ denote projection, model distribution, and
phonological factor.

\begin{figure*}[t]
  \centering
  \includegraphics[width=0.90\linewidth]{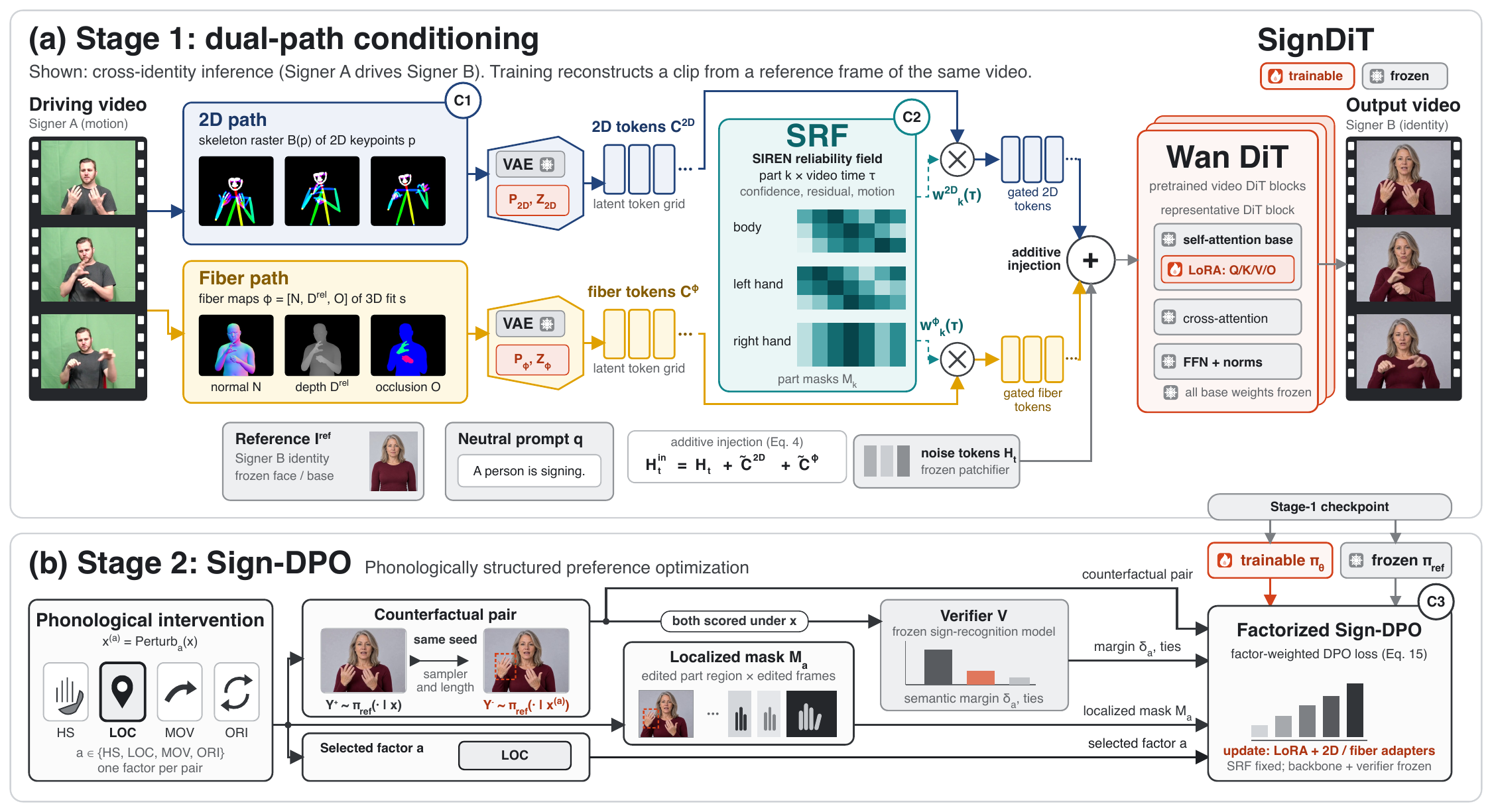}
  \caption{Overview of \methodname{}. \textbf{(a) Stage~1.} The driving
  video is converted into two inputs: a 2D skeleton (2D path) and maps of
  surface normal, relative depth, and occlusion order rendered from a 3D body
  fit (fiber path). A frozen VAE and a trainable condition adapter turn each
  input into tokens. The SIREN reliability field (SRF) predicts, for every
  body part and time, how much each path is trusted; the weighted tokens are
  added to the noise tokens of the video DiT. The panel shows cross-identity
  inference; in training, the reference frame comes from the driving video
  itself. \textbf{(b) Stage~2.} Sign-DPO edits one phonological factor of the
  input pose (handshape HS, location LOC, movement MOV, or orientation ORI)
  and generates a video from the original pose and one from the edited pose.
  A frozen sign recognizer (verifier $V$) keeps the pair only if the two
  videos show different signs, and the preference loss acts only on the edited
  region and frames (mask $M_a$). C1--C3 mark the components ablated in
  Section~\ref{sec:ablations}; Table~\ref{tab:notation} lists the symbols.}
  \label{fig:architecture}
\end{figure*}

SignDiT retains the reference, text, and face pathways of a pretrained
pose-guided video DiT \citep{wananimate2025} and replaces its pose path with
three components (Figure~\ref{fig:architecture}): projection-complementary 2D
and 3D cues (C1), a part-time reliability field (C2), and
phonological-counterfactual Sign-DPO (C3). They determine \emph{what} each path carries, \emph{how much} it is
trusted, and \emph{which outputs are semantically correct}.

\subsection{Projection-complementary paths}
\label{sec:projection_fiber}

\paragraph{Projection fibers.}
A 2D skeleton fixes where the hands are in the image, but not which way a palm
faces or which hand is in front. Let $s_f$ be a fitted articulated 3D body
state, $p_f$ the corresponding 2D keypoints, and $\Pi$ the camera projection.
The 3D states that share one projection, $\{s:\Pi(s)=p_f\}$, form its
\emph{projection fiber}; they differ in depth, front-to-back order, and palm
orientation. An RGB or shaded rendering of $s_f$ repeats image-plane position
and outline and conveys these differences only implicitly.

We instead construct two \emph{projection-complementary} paths.  The 2D path
takes a skeleton raster $B(p_f)$ from a 2D keypoint estimator.  The \emph{fiber
path} takes the cues that resolve what projection leaves ambiguous:
\begin{equation}
    \phi_f
    = \Phi(s_f;\Pi)
    = \big[N_f,\,D^{\mathrm{rel}}_f,\,O_f\big].
    \label{eq:fiber_maps}
\end{equation}
Here $N_f$ is a camera-coordinate surface-normal map,
$D^{\mathrm{rel}}_f(u)=D_f(u)-D_f(u_{\mathrm{root}})$ is root-relative depth,
normalized per sequence by a robust body-scale statistic, and $O_f$ records
the front-to-back order of the left hand, right hand, and torso wherever their
projections overlap.  We explicitly exclude texture, illumination, RGB/CS
shading, and a separate silhouette or binary-mask channel.  The support
of $N_f$ and $D^{\mathrm{rel}}_f$ retains the projected outline, while the
channels explicitly encode orientation, depth, and order. Scalar maps are
mapped to fixed three-channel encodings before the frozen VAE; the normal,
depth, and order latents are concatenated only inside the fiber path.
Table~\ref{tab:main_ablation} compares this allocation with alternatives.

\paragraph{Symmetric encoding and additive injection.}
Let $E_{\mathrm{vae}}$ be the frozen video VAE encoder and let
$P_{2\mathrm D}$ and $P_{\phi}$ be trainable patchifiers.  The two aligned
conditioning-token grids are
\begin{align}
    C^{2\mathrm D} &= Z_{2\mathrm D}\bigl(
        P_{2\mathrm D}(E_{\mathrm{vae}}(B(p_{1:F})))\bigr), \\
    C^{\phi} &= Z_{\phi}\bigl(P_{\phi}\bigl( \nonumber\\
      &\qquad \operatorname{concat}_{m\in\{N,D,O\}}
        E_{\mathrm{vae}}(m_{1:F})\bigr)\bigr),
    \label{eq:dual_path_tokens}
\end{align}
where $Z_{2\mathrm D}$ and $Z_{\phi}$ are zero-initialized output projections
\citep{controlnet2023}; each patchifier with its projection forms a
\emph{condition adapter}. Both grids match the noisy latent tokenization. For
frozen noise-patchifier output $H_t=P_z(z_t)$ (the noise tokens), the first DiT block receives
\begin{equation}
    H_t^{\mathrm{in}} = H_t + \widetilde C^{2\mathrm D}
        + \widetilde C^{\phi}.
    \label{eq:additive_injection}
\end{equation}
The tildes denote reliability modulation (Equation~\ref{eq:srf_broadcast}).
Zero initialization makes both paths
initially transparent; their shared injection mechanism isolates input content
in the C1 ablation.

\subsection{Part-conditioned reliability field}
\label{sec:reliability_field}

The two paths fail at different moments: the 2D detector loses fingertips under
motion blur, while the 3D fit becomes uncertain under hand--face occlusion. We
therefore weight each path separately for every body part and time.

Let $\mathcal K=\{\mathrm{body},\mathrm{left},\mathrm{right}\}$ be the set of
body parts.  For each part $k$ and frame $f$, we compute three observed
statistics: mean 2D keypoint confidence $c^{2\mathrm D}_{k,f}$, normalized 3D
fitting/reprojection residual $r^{\phi}_{k,f}$ (larger is worse), and mean
2D motion magnitude $m_{k,f}$.  We linearly interpolate these framewise
measurements to functions of video time and write
$u_k(\tau)=[c^{2\mathrm D}_k(\tau),r^{\phi}_k(\tau),m_k(\tau)]$.
A sinusoidal representation network (SIREN) \citep{siren2020} then defines
\begin{align}
    &(h^{2\mathrm D}_k(\tau),h^\phi_k(\tau))
      = g_\eta\!\left(e_k,\tau,u_k(\tau)\right), \\
    &w^{2\mathrm D}_k(\tau)
      = w_{\min}+(1-w_{\min})\sigma(h^{2\mathrm D}_k(\tau)),
      \label{eq:srf_2d}\\
    &w^\phi_k(\tau) = \sigma(h^\phi_k(\tau)).
      \label{eq:srf_phi}
\end{align}
where $e_k$ is a learned part embedding.  We call $g_\eta$ with its two
outputs the SIREN reliability field (SRF).  The output biases are initialized so
that both weights are close to one.  We use $w_{\min}=0.5$ by default: removing
the fiber path leaves a 2D-consistent ambiguity set that the video prior can
complete, whereas removing the 2D path discards the primary image-plane
trajectory. The asymmetric ranges in Equations~\ref{eq:srf_2d}--\ref{eq:srf_phi} encode
these complementary roles.

To apply the scalar weights, we form soft latent-resolution part masks
$M_{k,f}$ from dilated convex hulls of the corresponding 2D keypoints.  Hand
masks take precedence over the body mask and the masks are normalized to a
partition of unity.  For a token at spatial location $i$ and time $\tau_f$,
\begin{align}
    \widetilde C^{r}_{f,i}
      &= \bar w^r_{f,i} C^r_{f,i},
      \qquad r\in\{2\mathrm D,\phi\}, \nonumber\\
    \bar w^r_{f,i}
      &= \sum_{k\in\mathcal K}M_{k,f,i}w^r_k(\tau_f).
    \label{eq:srf_broadcast}
\end{align}

\subsection{Stage 1: reconstruction training}
\label{sec:stage1}

We train both patchifiers and zero projections, the reliability field, and
self-attention $Q/K/V/O$ LoRA \citep{lora2022}; the VAE, noise patchifier,
remaining DiT blocks, reference path, and face block stay frozen.

Let $z_0=E_{\mathrm{vae}}(Y)$, let $\epsilon\sim\mathcal N(0,I)$, and let
$z_t=\alpha(t)z_0+\sigma(t)\epsilon$ follow the base model's flow schedule
\citep{flowmatching2023}.
The target velocity is
$v^*(z_0,\epsilon,t)=\dot\alpha(t)z_0+\dot\sigma(t)\epsilon$.  With
$x=(I^{\mathrm{ref}},q,p_{1:F},\phi_{1:F})$, Stage~1 minimizes
\begin{equation}
    \mathcal L_{\mathrm{FM}}
      = \mathbb E_{Y,x,t,\epsilon}
        \bigl\|v^*(z_0,\epsilon,t)
        -v_\theta(z_t,t\mid x)\bigr\|_2^2.
    \label{eq:stage1_fm}
\end{equation}
The reliability field $g_\eta$ is learned end to end through
Equation~\ref{eq:stage1_fm}. Reference and text conditions are independently
dropped with probability $0.05$ to retain the base model's classifier-free
guidance interface \citep{cfg2022}. In all pose-driven experiments, $q$ is a fixed generic
prompt, so semantic content is carried by the driving motion.

\subsection{Sign-DPO: phonologically structured preference optimization}
\label{sec:sign_dpo}

Reconstruction penalizes harmless texture variation and meaning-changing
finger or palm errors alike.  We therefore add a second stage based on direct preference optimization (DPO) \citep{dpo2023}, using the
Stage~1 model as a frozen reference policy $\pi_{\mathrm{ref}}$.  In contrast
to a single video-level preference, Sign-DPO factorizes supervision over
$\mathcal A=\{\mathrm{HS},\mathrm{LOC},\mathrm{MOV},\mathrm{ORI}\}$,
corresponding to handshape, location, movement, and palm/finger orientation.

\paragraph{Conditional counterfactual pairs.}
For a training condition $x$ with target gloss $g$, we select one factor
$a\in\mathcal A$ and apply a factor-specific edit
\begin{equation}
  \begin{gathered}
    x^{(a)}=\operatorname{Perturb}_a(x),\\
    Y^+\sim\pi_{\mathrm{ref}}(\cdot\mid x),\quad
    Y^-\sim\pi_{\mathrm{ref}}(\cdot\mid x^{(a)}).
  \end{gathered}
    \label{eq:counterfactual_pair}
\end{equation}
We use matched reference images, neutral prompts, lengths, samplers, and random
seeds, so the candidate videos differ as little as possible outside the edited
factor.  After each edit, the full condition sequence is re-rendered, so the 2D
and fiber paths describe the same motion (Appendix~\ref{app:implementation}). Accepted edits
correspond to attested lexical minimal pairs or fluent-signer-validated
contrasts, keep non-target phonological annotations within pre-specified
tolerances, and satisfy kinematic and visual-quality thresholds. The resulting
negative expresses a different lexical item at matched visual quality.

Although $Y^-$ is generated from $x^{(a)}$, both videos are scored during DPO
under the \emph{same target condition} $x$:
$\pi_\theta(Y^+\mid x)$ versus $\pi_\theta(Y^-\mid x)$.

Let $V(g\mid Y)$ be a frozen sign-recognition verifier and let $g^{(a)}$ be
the gloss induced by the edit.  We keep a pair only if $V$ recognizes $Y^+$ as
$g$ and $Y^-$ as $g^{(a)}$, both above a confidence threshold.  If $V$ assigns
the same gloss to both, or if their target log-probabilities differ by less
than $\varepsilon_{\mathrm{tie}}$, the pair is a tie and is excluded from
training. The retained
semantic margin is
\begin{equation}
  \begin{aligned}
    \delta_a
      = \gamma\bigl[
        &\log V(g\mid Y^+)\\
        &-\log V(g\mid Y^-)
        -\varepsilon_{\mathrm{tie}}
      \bigr]_+,
  \end{aligned}
    \label{eq:semantic_margin}
\end{equation}
with gradients stopped through $V$; an independent recognizer evaluates final
videos.

\paragraph{Phonology-localized credit.}
The edit in Equation~\ref{eq:counterfactual_pair} also defines where the two
videos are allowed to affect the preference objective.  We construct a latent
spatiotemporal mask $M_a=S_a\otimes T_a$.  The temporal component $T_a$
contains frames in which $x$ and $x^{(a)}$ differ, with a small temporal
dilation.  The spatial component reuses the part regions from
Equation~\ref{eq:srf_broadcast}: hands for HS and ORI, hand plus contact locus
for LOC, and the swept hand trajectory for MOV.  Thus both the negative and
its credit-assignment mask follow from the same intervention.  For a tensor
$A$, the normalized masked norm is
$\|A\|_{M_a}^2=\sum_j M_{a,j}A_j^2/(\sum_j M_{a,j}+\varepsilon)$.

\paragraph{Factorized flow-DPO objective.}
Following diffusion preference optimization \citep{diffusiondpo2023}, we replace
the exact sequence-level DPO advantage (Appendix~\ref{app:dpo_advantage}) with
a matched-noise denoising surrogate.  For the same diffusion time $t$ and
Gaussian noise $\epsilon$ in both elements of a pair, and omitting the shared
arguments $(x,t,\epsilon)$, define
\begin{align}
    d_\theta(Y;M_a)
      &= \left\|v^*-v_\theta(z_t,t\mid x)\right\|_{M_a}^2,\\
    \Delta_\theta^{a}(Y)
      &= d_\theta(Y;M_a)-d_{\mathrm{ref}}(Y;M_a),\\
    \widehat A_\theta^a
      &= \omega(t)\bigl[
          \Delta_\theta^{a}(Y^-)-\Delta_\theta^{a}(Y^+)\bigr],
    \label{eq:flow_dpo_surrogate}
\end{align}
where $\omega(t)>0$ is the schedule-dependent weight.  The final
objective is
\begin{equation}
  \begin{aligned}
    \mathcal L_{\mathrm{Sign\text{-}DPO}}
    = \sum_{a\in\mathcal A}\lambda_a\,
      \mathbb E_{\mathcal D_a,t,\epsilon}
      \bigl[&-\log\sigma\bigl(\\[-1.5ex]
        &\beta\widehat A_\theta^a-\delta_a\bigr)\bigr],
  \end{aligned}
    \label{eq:sign_dpo}
\end{equation}
where $\mathcal D_a$ contains only valid, non-tied pairs for factor $a$.  We
use equal $\lambda_a$ by default, preventing factors with more easily mined
pairs from dominating.  The positive margin $\delta_a$ requires a larger
policy advantage for verifier-clear semantic contrasts.  Table~\ref{tab:ablation_c3}
ablates each of these choices.

\subsection{Stage 2 and inference}
\label{sec:stage2}

Stage~2 initializes $\pi_\theta$ and frozen $\pi_{\mathrm{ref}}$ from the same
Stage~1 checkpoint. Equation~\ref{eq:sign_dpo} updates the self-attention LoRA
and condition adapters while keeping the reliability field, pretrained
backbone, and verifier frozen. Stage~2 uses isolated-sign pairs to refine a model trained on
continuous signing; Section~\ref{sec:ablations} evaluates boundary flicker and
sentence-level performance after this refinement.

At inference, the 2D keypoints, 3D fit, and reliability statistics are computed
once from the driver. We evaluate the field at $\tau_{1:F}$, form
Equation~\ref{eq:additive_injection}, and run the base sampler with standard
classifier-free guidance \citep{cfg2022}. Pair generation, gloss annotations,
and the verifier are training-only and add no inference cost. For a single 3D
pose source without estimator diagnostics (a pose library or a text-to-pose
model), the 2D path is drawn from the projected joints and
$c^{2\mathrm D}_k$, $r^{\phi}_k$ are set to constants
(Appendix~\ref{app:single_source}).

%% file: sections/04_experiments.tex
\section{Experiments}
\label{sec:experiments}

\subsection{Experimental protocol}
\label{sec:exp_setup}

\paragraph{Protocols and data.}
Self-reenactment takes the reference and driver from one test video, with
the reference outside the evaluated window, providing aligned ground truth for
reconstruction and ablations. Cross-identity animation pairs a reference from
signer A with a driver from signer B; identity metrics use A and pose/semantic
metrics use B. Pairing, shape alignment, crop, duration, and seed are shared.
We train on the official training splits and evaluate the official test splits
of How2Sign (ASL) \citep{how2sign2021}, CSL-Daily (CSL)
\citep{csldaily2021}, and Phoenix (DGS) \citep{phoenix14t2018}. No test clip
enters training; the official splits share signers, so self-reenactment
test signers are seen in training by every method trained on these splits,
while cross-identity references are unseen synthetic identities that
do not depict dataset participants; the drivers in both protocols come
from the same test splits (Table~\ref{tab:datasets}, Appendix~\ref{app:data}).

\paragraph{Baselines.}
Baselines cover sign-specific transfer (SignMimic \citep{signmimic2026}), local
hand/face adaptation (SignRefine \citep{signrefine2026}), 3D control with
Bias-Aware DPO (SCAIL-2 \citep{scail22026}), and the Wan2.2-Animate backbone
\citep{wananimate2025}. Official checkpoints and settings are used when
available; $\dagger$ marks our SignRefine reimplementation. Implementation
and checkpoint provenance appear in Appendix~\ref{app:implementation}.

\paragraph{Metrics and statistics.}
SSIM/LPIPS \citep{ssim2004,lpips2018}, FID/FVD \citep{fid2017,fvd2019}, and
ArcFace \citep{arcface2019} measure reconstruction, realism, and identity;
H-PCK plus palm, depth, and occlusion metrics measure articulation.
In Table~\ref{tab:main_fidelity}, H-PCK uses DWPose and the palm and
occlusion metrics refit SMPL-X, the estimators that also produce our
conditioning. We therefore report these three separately, and
Table~\ref{tab:indep} recomputes them against the real video with evaluators
that play no part in our conditioning (ViTPose and WiLoR;
Appendix~\ref{app:indep_metrics}). SpaMo on
How2Sign \citep{spamo2025} and CV-SLT on Phoenix/CSL-Daily \citep{cvslt2024}
provide BLEU-4 back-translation \citep{bleu2002} against the full-sentence
references.
Minimal-pair (MP) accuracy is judged by SIGNET \citep{signet2026}, which
is disjoint from the training verifier; the test pairs share no gloss
contrast with the 915 training contrasts (Appendix~\ref{app:mp_protocol}).
Sentences longer than one 77-frame window are generated in full by
segment-wise continuation (Appendix~\ref{app:data}).
All methods share one seed per clip; Appendix~\ref{app:uncertainty}
reports paired-bootstrap 95\% intervals and the spread over three generation
seeds.

\subsection{Main quantitative results}
\label{sec:main_results}

\paragraph{Self-reenactment and cross-identity fidelity.}
\begin{table*}[t]
  \centering
  \scriptsize
  \setlength{\tabcolsep}{2.8pt}
  \begin{tabular}{ll@{\hspace{7pt}}rrrrrr@{\hspace{10pt}}rrrrrr}
    \toprule
    & & \multicolumn{6}{c}{\textbf{(a) Self-reenactment (paired)}} & \multicolumn{6}{c}{\textbf{(b) Cross-identity (distributional)}}\\
    \cmidrule(r{8pt}){3-8}\cmidrule{9-14}
    Dataset & Method & SSIM $\uparrow$ & LPIPS $\downarrow$ & FVD $\downarrow$ & H-PCK $\uparrow$ & Palm $\downarrow$ & HH-Occ. $\uparrow$
      & FID $\downarrow$ & FVD $\downarrow$ & ArcFace $\uparrow$ & H-PCK $\uparrow$ & Palm $\downarrow$ & HH-Occ. $\uparrow$\\
    \midrule
    How2Sign
      & SignMimic & 0.837 & 0.134 & 913 & 0.384 & 27.3 & 0.781
        & 75.3 & 1090 & 0.384 & 0.338 & 31.2 & 0.752\\
      & SignRefine$^{\dagger}$ & 0.863 & \underline{0.106} & 637 & \underline{0.492} & 23.1 & 0.824
        & 58.4 & 673 & 0.523 & \underline{0.447} & 24.6 & 0.794\\
      & SCAIL-2 & \underline{0.872} & \textbf{0.0942} & \underline{468} & 0.471 & \underline{8.6} & \underline{0.886}
        & 54.7 & \textbf{528} & 0.561 & 0.428 & \textbf{17.3} & \underline{0.861}\\
      & Wan2.2-Animate & 0.855 & 0.108 & 542 & 0.407 & 29.4 & 0.798
        & \underline{51.6} & 594 & \underline{0.582} & 0.361 & 35.1 & 0.776\\
      & \textbf{SignDiT (Ours)} & \textbf{0.890} & 0.117 & \textbf{272} & \textbf{0.517} & \textbf{5.1} & \textbf{0.957}
        & \textbf{36.0} & \underline{543} & \textbf{0.647} & \textbf{0.498} & \underline{18.6} & \textbf{0.925}\\
    \midrule
    CSL-Daily
      & SignMimic & 0.861 & 0.114 & 763 & 0.412 & 23.7 & 0.803
        & 64.8 & 917 & 0.428 & 0.371 & 27.4 & 0.768\\
      & SignRefine$^{\dagger}$ & 0.879 & \underline{0.0885} & 491 & \underline{0.531} & 17.2 & 0.846
        & 47.6 & 562 & 0.547 & \underline{0.482} & \underline{20.3} & 0.812\\
      & SCAIL-2 & \underline{0.893} & \textbf{0.0771} & \underline{387} & 0.508 & \underline{7.4} & \underline{0.905}
        & 44.9 & \underline{483} & 0.583 & 0.461 & \textbf{13.1} & \underline{0.874}\\
      & Wan2.2-Animate & 0.872 & 0.0934 & 456 & 0.441 & 25.8 & 0.821
        & \underline{42.7} & 519 & \underline{0.604} & 0.392 & 28.7 & 0.793\\
      & \textbf{SignDiT (Ours)} & \textbf{0.919} & 0.101 & \textbf{255} & \textbf{0.589} & \textbf{2.5} & \textbf{0.964}
        & \textbf{32.0} & \textbf{475} & \textbf{0.675} & \textbf{0.564} & \textbf{13.1} & \textbf{0.949}\\
    \midrule
    Phoenix
      & SignMimic & 0.804 & 0.183 & 1060 & 0.312 & 33.6 & 0.746
        & 87.6 & 1210 & 0.346 & 0.272 & 37.8 & 0.724\\
      & SignRefine$^{\dagger}$ & 0.822 & 0.154 & 771 & \underline{0.397} & 26.8 & 0.788
        & 69.4 & 847 & 0.476 & \underline{0.359} & 31.3 & 0.763\\
      & SCAIL-2 & \underline{0.834} & \underline{0.142} & \underline{638} & 0.386 & \underline{18.5} & \underline{0.863}
        & 62.8 & \underline{704} & 0.518 & 0.357 & \underline{22.6} & \underline{0.831}\\
      & Wan2.2-Animate & 0.815 & 0.163 & 723 & 0.334 & 35.9 & 0.772
        & \underline{59.5} & 776 & \underline{0.551} & 0.288 & 39.4 & 0.748\\
      & \textbf{SignDiT (Ours)} & \textbf{0.892} & \textbf{0.130} & \textbf{259} & \textbf{0.563} & \textbf{5.9} & \textbf{0.932}
        & \textbf{35.0} & \textbf{513} & \textbf{0.629} & \textbf{0.523} & \textbf{12.7} & \textbf{0.913}\\
    \bottomrule
  \end{tabular}
  \caption{Fidelity on How2Sign, CSL-Daily, and Phoenix under (a) paired
  reconstruction and (b) cross-identity evaluation. H-PCK is hand PCK@0.05;
  Palm is angular error; HH-Occ. is balanced hand--hand occlusion accuracy.
  Best/second results are bold/underlined; $\dagger$ marks our reimplementation.}
  \label{tab:main_fidelity}
\end{table*}

On the 18 reconstruction, realism, and identity measures, \methodname{} is best
on 15, reducing self-reenactment FVD by 34.1--59.4\% and cross-identity FID by
25.1--41.2\%, and raising ArcFace by 0.065--0.078. The exceptions are LPIPS on
How2Sign and CSL-Daily and cross-identity FVD on How2Sign. Counting the hand
metrics as well, it is best or tied best on 32 of 36 measures.

\paragraph{Independent hand evaluation.}
Because those hand metrics share estimators with our conditioning, we rely on
Table~\ref{tab:indep}, computed on How2Sign, for hand fidelity. \methodname{} is best on all six
measures. In self-reenactment, palm error is 9.8$^\circ$ versus 15.4$^\circ$ for
SCAIL-2, and occlusion accuracy 0.949 versus 0.830. In cross-identity
evaluation, the palm margin over SCAIL-2 is small (21.3$^\circ$ versus
22.0$^\circ$).

\begin{table}[t]
  \centering
  \scriptsize
  \setlength{\tabcolsep}{2.2pt}
  \begin{tabular}{lrrrr@{\hspace{6pt}}rrr}
    \toprule
    & \multicolumn{4}{c}{Self-reenactment} & \multicolumn{3}{c}{Cross-identity}\\
    \cmidrule(r{5pt}){2-5}\cmidrule{6-8}
    Method & PCK$^{\ast}$ & Palm$^{\ast}$ & Occ.$^{\ast}$ & Det.
      & PCK$^{\ast}$ & Palm$^{\ast}$ & Occ.$^{\ast}$\\
    \midrule
    SignMimic & 0.363 & 29.8 & 0.751 & 0.880 & 0.345 & 31.6 & 0.750\\
    SignRefine$^{\dagger}$ & \underline{0.508} & 24.2 & 0.779 & \underline{0.923} & \underline{0.447} & 25.5 & 0.735\\
    SCAIL-2 & 0.454 & \underline{15.4} & \underline{0.830} & 0.862 & 0.426 & \underline{22.0} & \underline{0.805}\\
    Wan2.2-Animate & 0.426 & 29.9 & 0.753 & 0.862 & 0.381 & 38.5 & 0.737\\
    \textbf{SignDiT (Ours)} & \textbf{0.553} & \textbf{9.8} & \textbf{0.949} & \textbf{0.967} & \textbf{0.492} & \textbf{21.3} & \textbf{0.881}\\
    \bottomrule
  \end{tabular}
  \caption{Hand metrics on How2Sign with evaluators not used in our conditioning:
  ViTPose for H-PCK$^{\ast}$ ($\uparrow$); WiLoR for Palm$^{\ast}$ (degrees,
  $\downarrow$) and HH-Occ.$^{\ast}$ ($\uparrow$). Det.: two-hand detection
  rate.}
  \label{tab:indep}
\end{table}

\paragraph{Back translation.}
Table~\ref{tab:backtranslation} measures semantic fidelity by translating each
generated video back to spoken-language text. \methodname{} scores
27.64/11.45/27.13 BLEU-4 on Phoenix/How2Sign/CSL-Daily, beating the strongest
generated baselines by 3.79/3.22/3.75 points and remaining within
1.83 points of real video; the Phoenix difference from real video is
$+0.21$ (95\% interval $[-0.91,+1.33]$). After matching source resolution
and compression bitrate, \methodname{} scores 27.09, below real video, and
its margin over SCAIL-2 remains 3.45 BLEU-4 (3.79 before)
(Appendix~\ref{app:judges}).

\begin{table}[t]
  \centering
  \scriptsize
  \setlength{\tabcolsep}{3.0pt}
  \begin{tabular}{lrrr}
    \toprule
    Method & Phoenix (DGS) & How2Sign (ASL) & CSL-Daily (CSL)\\
           & BLEU-4 $\uparrow$ & BLEU-4 $\uparrow$ & BLEU-4 $\uparrow$\\
    \midrule
    SignMimic & 18.63 & 6.41 & 17.92\\
    SignRefine$^{\dagger}$ & 22.41 & 7.86 & 21.74\\
    SCAIL-2 & \underline{23.85} & 7.12 & \underline{23.38}\\
    Wan2.2-Animate & 20.72 & \underline{8.23} & 20.49\\
    \textbf{SignDiT (Ours)} & \textbf{\finalphoenixbleu} & \textbf{\finalhowtwobleu} & \textbf{\finalcslbleu}\\
    \midrule
    Real video & 27.43 & 13.28 & 28.79\\
    \bottomrule
  \end{tabular}
  \caption{Back-translation BLEU-4 with language-matched models on the
  self-reenactment clips of Table~\ref{tab:main_fidelity}(a). Best/second
  generated-video results are bold/underlined; $\dagger$ marks our
  reimplementation.}
  \label{tab:backtranslation}
\end{table}

\subsection{Qualitative and human evaluation}

\begin{figure*}[t]
  \centering
  \includegraphics[width=0.68\linewidth,trim={0 297.84bp 0 0bp},clip]{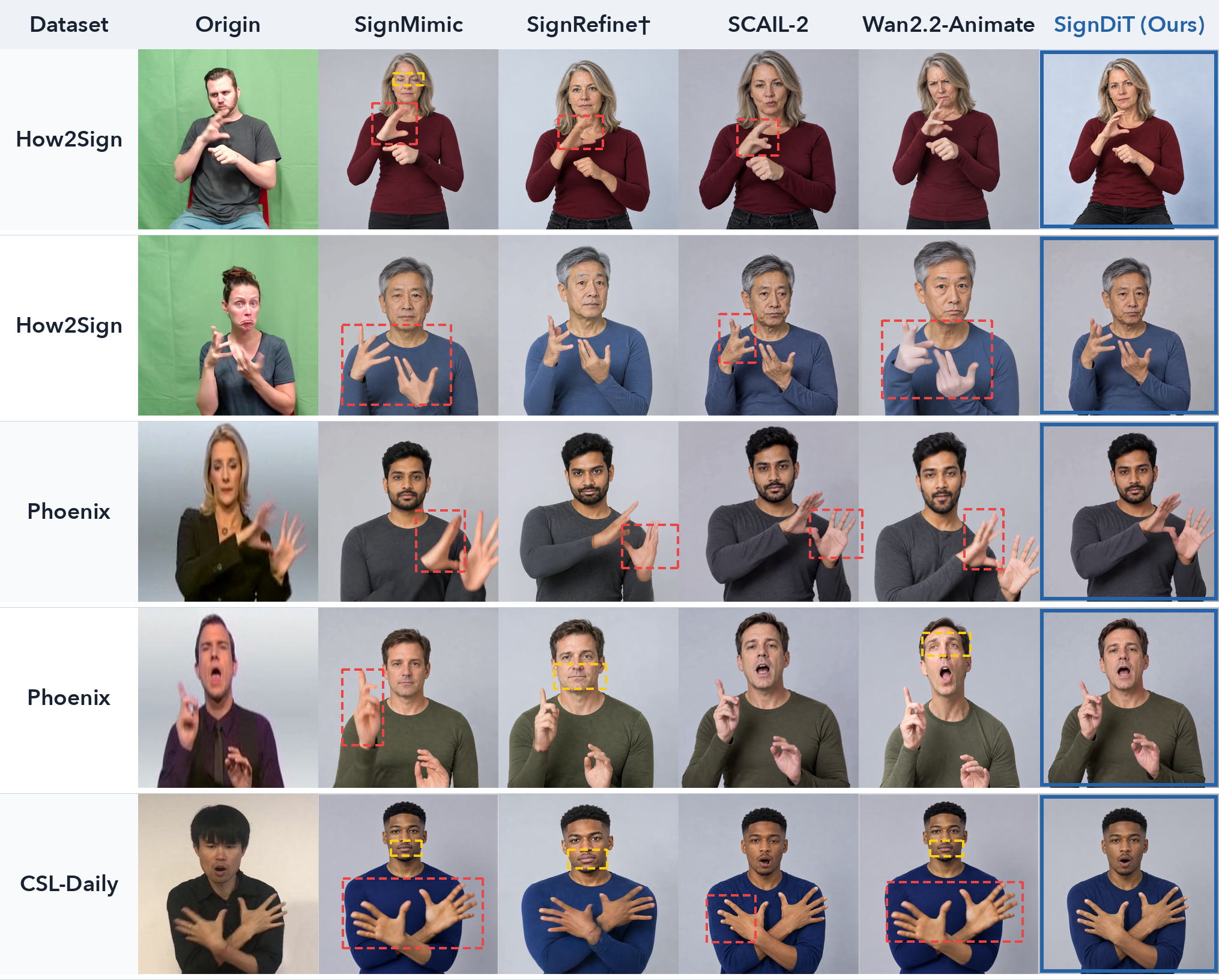}\par
  \nointerlineskip
  \includegraphics[width=0.68\linewidth,trim={0 149.04bp 0 168.24bp},clip]{figures/qualitative_main_annotated.png}\par
  \nointerlineskip
  \includegraphics[width=0.68\linewidth,trim={0 0bp 0 317.04bp},clip]{figures/qualitative_main_annotated.png}\par
  \caption{Qualitative comparison (all five cases in
  Figure~\ref{fig:qualitative_full}). Dashed boxes: hand (red) and face
  (yellow) errors.}
  \label{fig:qualitative_main}
\end{figure*}

\paragraph{Qualitative comparison.}
Figures~\ref{fig:qualitative_main} and~\ref{fig:qualitative_full} compare representative cases spanning fine
handshape, two-hand crossing, open-hand articulation, and hand--face occlusion.
All methods share the driver time and signer-centered crop;
Appendix~\ref{app:qualitative} shows motion over time.

\paragraph{Native-signer preference and intelligibility.}
Eight native ASL signers completed IRB-approved,
blinded cross-identity comparisons and recognition on ASL clips. SignDiT was preferred to SignMimic,
SignRefine, SCAIL-2, and Wan2.2-Animate in 94/85/78/76\% of comparisons
(ties: 5/8/14/16\%). SignDiT reaches 88\% free-response sign accuracy, and participants reported
understanding 85\% of its sentences (Appendix~\ref{app:human_protocol}).
Even when each participant counts as a single sample ($\rho=1$), the
interval for preferring SignDiT stays above 50\% against SignMimic and
SignRefine (Table~\ref{tab:human_preference}).

\subsection{Ablation Studies}
\label{sec:ablations}
Matched How2Sign ablations change one component at a time
(Table~\ref{tab:main_ablation}). Appendix~\ref{app:full_ablations} reports all
variants and run-to-run variation; Table~\ref{tab:bootstrap} gives bootstrap
intervals.

\paragraph{C1: Conditioning.}
Against a complete render with matched adapters and tokens, fiber maps improve
palm error $19^\circ\!\to7^\circ$, FVD $401\!\to305$, and BLEU-4
$9.04\!\to9.88$. Removing any one channel lowers BLEU-4 and raises FVD
(Table~\ref{tab:ablation_c1}).

\paragraph{C2: Reliability.}
The SIREN reliability field (SRF) gives the best FVD (\stageonefvd{}) and the
lowest flicker: 0.012, versus 0.021 without a gate and 0.027 for a framewise
MLP. Its benefit is temporal stability: the FVD and flicker intervals
exclude zero, while the BLEU-4 interval ($+0.21$) does not
(Tables~\ref{tab:ablation_c2} and~\ref{tab:bootstrap}).

\paragraph{C3: Preference.}
Pairs come from WLASL/MS-ASL glosses that differ mainly in one factor; 7,601 of
15,327 candidates are retained (Table~\ref{tab:dpo_pair_audit}), and their edits
are nearly as smooth as real clips (1.05$\times$ the median peak boundary
acceleration; Table~\ref{tab:continuity}). Vanilla Diffusion-DPO raises
MP accuracy $0.63\!\to0.70$ but worsens FVD ($\stageonefvd\!\to310$); Sign-DPO
reaches 0.79 with the best FVD (272) and BLEU-4 (\finalhowtwobleu).

\emph{Transfer.} Although all pairs are isolated ASL signs, Sign-DPO raises
BLEU-4 over Stage~1 by 14.2\%, 14.8\%, and 5.5\% on How2Sign, Phoenix, and
CSL-Daily. A generic degraded-hand control recovers less than half of this gain
in every language (Table~\ref{tab:stage2_by_language}). The gain holds from the
shortest to the longest How2Sign sentences ($+$1.22 versus $+$1.10), and
flicker at sign-to-sign joins falls from 0.0113 to 0.010
(Table~\ref{tab:coarticulation}).

\begin{table}[t]
  \centering
  \scriptsize
  \setlength{\tabcolsep}{4pt}
  \begin{tabular}{lrrrr}
    \toprule
    Variant & H-PCK $\uparrow$ & FVD $\downarrow$ & Direct & BLEU-4 $\uparrow$\\
    \midrule
    \multicolumn{5}{l}{\emph{C1: conditioning (direct metric: palm error $\downarrow$)}}\\
    2D only & 0.47 & 604 & 29 & 8.27\\
    2D + full rendering & 0.51 & 401 & 19 & 9.04\\
    2D + render + normal/depth & 0.52 & 355 & 12 & 9.43\\
    \textbf{2D + fiber maps} & 0.52 & 305 & 7 & 9.88\\
    \midrule
    \multicolumn{5}{l}{\emph{C2: reliability (direct metric: hand flicker $\downarrow$)}}\\
    No gate & 0.50 & 333 & 0.021 & 9.82\\
    Per-frame MLP & 0.49 & 312 & 0.027 & 9.51\\
    \textbf{SIREN field (SRF)} & \stageonepck & \stageonefvd & 0.012 & \stageonebleu\\
    \midrule
    \multicolumn{5}{l}{\emph{C3: preference (direct metric: MP accuracy $\uparrow$)}}\\
    Stage 1 only & \stageonepck & \stageonefvd & 0.63 & \stageonebleu\\
    Vanilla Diffusion-DPO & 0.50 & 310 & 0.70 & 10.17\\
    Local random-mask DPO & 0.52 & 298 & 0.66 & 10.52\\
    \textbf{Sign-DPO} & 0.52 & 272 & 0.79 & \finalhowtwobleu\\
    \bottomrule
  \end{tabular}
  \caption{Matched ablations on How2Sign; C1--C3 follow
  Figure~\ref{fig:architecture}. MP is minimal-pair accuracy.}
  \label{tab:main_ablation}
\end{table}

\subsection{Applications beyond a driving video}
\label{sec:applications}
\begin{table}[t]
  \centering
  \scriptsize
  \setlength{\tabcolsep}{2.3pt}
  \begin{tabular}{lrrrr}
    \toprule
    Method & BLEU-4 $\uparrow$ & Flicker $\downarrow$ & ID $\uparrow$ & Natural. $\uparrow$\\
    \midrule
    Source-video concatenation & 8.7 & 0.038 & 0.52 & 1.9\\
    Per-word SignDiT + video concat. & 8.1 & 0.029 & 0.77 & 2.6\\
    One-pass Wan2.2-Animate & 7.3 & 0.018 & 0.75 & 3.3\\
    One-pass SignDiT w/o SRF & 8.5 & 0.014 & 0.91 & 3.9\\
    \textbf{One-pass SignDiT} & 9.0 & 0.010 & 0.94 & 4.3\\
    \bottomrule
  \end{tabular}
  \caption{Word-library composition on 50 ASL sequences: boundary flicker,
  ID consistency, and naturalness (signer MOS, 1--5, on 20; 160 ratings per
  method).}
  \label{tab:stitching_main}
\end{table}

\paragraph{Word-library composition.}
As in lexicon-based generation \citep{motionchoreographer2025}, a sign library
supplies one pose clip per gloss; the clips are joined in pose
space and rendered in one pass (Appendix~\ref{app:stitching}). On 50 ASL
sequences (Table~\ref{tab:stitching_main}), one-pass \methodname{} leads on all
four measures.

\paragraph{Text-generated poses.}
SOKE \citep{soke2025} generates SMPL-X sequences from the How2Sign test
sentences. The 2D path is drawn from their projected joints and the estimator
diagnostics are set to constants. Without retraining, \methodname{} reaches 383
FVD, below all video-driven baselines (468--913), and 7.82 BLEU-4, within their
6.41--8.23 range. With only video-fitted SMPL-X as input, it
reaches 344 FVD and 10.68 BLEU-4 (Table~\ref{tab:single_source}).

\paragraph{Cost.}
\methodname{} is an offline renderer and does not target real-time use. Its
conditioning adds no tokens, so sampling takes 1.04$\times$ Wan2.2-Animate's
time. Pose preprocessing takes 0.70\,s per frame, mostly SMPL-X fitting, and is
skipped when an SMPL-X sequence is supplied. Training takes 2,500 H100
GPU-hours, excluding preprocessing and pair generation
(Table~\ref{tab:implementation}).

%% file: sections/05_conclusion.tex
\section{Conclusion}
\label{sec:discussion}

\methodname{} renders pose sequences as sign-language video by separating
complementary geometry, weighting it by reliability, and aligning the output
with phonological contrast. It improves hand fidelity and back-translation, and
native ASL signers prefer it to all four baselines. The same renderer accepts
recorded, library, and text-generated poses.

%% file: sections/06_limitations.tex
\section*{Limitations}

Our signer study has eight participants and covers ASL, while CSL and DGS are evaluated with
language-matched automatic judges; extending signer studies to these languages
is future work. Its recognition and comprehension rates were collected on
\methodname{} videos only, without a real-video reference. Non-manual markers are carried by the pretrained face pathway,
which we keep frozen; jointly modeling them with the manual channels is a
natural next step. Rendering quality depends on the input poses: errors of the
2D detector or the 3D fit are down-weighted by the reliability field, not
corrected. The 14B backbone and per-frame SMPL-X fitting restrict
\methodname{} to offline use. SOKE-driven generation is evaluated on How2Sign
(Appendix~\ref{app:single_source}); extending text-driven evaluation across
languages and upstream generators, and mining Sign-DPO contrasts that arise
only through co-articulation, are future work.

%% file: sections/07_ethics.tex
\section*{Ethical Considerations}

Cross-identity sign animation supports accessible content creation, but it can
also make a person appear to sign incorrect or falsely attributed content. We
use public datasets only under their license terms and animate synthetic reference
identities that do not depict dataset participants. Our human-subject study
with native ASL signers was approved by an Institutional Review Board (IRB)
before recruitment, and all participants gave informed consent and were fairly
compensated (Appendix~\ref{app:human_protocol}). Generated
videos will be labeled as synthetic, impersonation is prohibited in the model
card, and high-stakes use requires review by qualified signers
(Appendix~\ref{app:ethics}).

%% file: sections/appendix.tex
\section{Implementation and Reproducibility Details}
\label{app:implementation}

This appendix records the implementation and evaluation protocols.

\subsection{Model configuration}

\begin{table*}[t]
  \centering
  \footnotesize
  \begin{tabular}{p{0.32\linewidth}p{0.62\linewidth}}
    \toprule
    Item & Resolved value\\
    \midrule
    Backbone checkpoint & Wan2.2-Animate-14B\\
    Resolution / frames / frame rate & $512\times896$; 77; 30 fps\\
    VAE spatial / temporal compression & $8\times$ / $4\times$\\
    LoRA rank / $\alpha$ / target modules & 64 / 64 / self-attn. $Q/K/V/O$\\
    Fiber-map channel encoding & Normal $(n_x,n_y,n_z)$; replicated depth
      $(d,d,d)$; fixed three-channel order code. The three RGB-compatible inputs
      give 9 VAE-input channels and approximately $3\times16=48$ latent channels.\\
    SIREN layers / width / frequencies & 4 affine layers; 256;
      $\omega_0=30$, $\omega_{\mathrm{hidden}}=3$\\
    2D reliability lower bound $w_{\min}$ & 0.5\\
    Stage-1 optimizer / LR / schedule & AdamW; $10^{-4}$; cosine with 1k-step warmup\\
    Stage-1 steps / batch / grad. accumulation & 40k; 1/GPU; 4
      (8 GPUs, effective batch 32)\\
    Stage-2 optimizer / LR / steps & AdamW; $10^{-5}$; 5k\\
    DPO $\beta$ / $\gamma$ / $\varepsilon_{\mathrm{tie}}$ & 0.2 / 0.1 / 0.2\\
    Classifier-free condition dropout & 0.05 each for reference and text\\
    Precision / gradient clipping & bfloat16 / 1.0\\
    Sampling solver / steps / CFG scale & DPM++; 25; 1.5\\
    Training hardware / GPU-hours & 8 NVIDIA H100 GPUs; 2,000 (Stage~1) + 500
      (Stage~2) training GPU-h, excluding pose preprocessing and
      preference-pair generation\\
    \bottomrule
  \end{tabular}
  \caption{Implementation settings.}
  \label{tab:implementation}
\end{table*}

\begin{table*}[t]
  \centering
  \scriptsize
  \setlength{\tabcolsep}{4.5pt}
  \begin{tabular}{p{0.115\linewidth}p{0.265\linewidth}p{0.25\linewidth}p{0.275\linewidth}}
    \toprule
    Method & Initialization / weights & Original training source & Sign-language adaptation\\
    \midrule
    SignMimic & Official SignMimic checkpoint &
      See \citet{signmimic2026} & Official sign-language-trained weights\\
    SignRefine$^{\dagger}$ & Paper-based reimplementation &
      How2Sign, CSL-Daily, and Phoenix official train splits & Paper-specified local-adapter/LoRA training\\
    SCAIL-2 & Official checkpoint\newline\texttt{zai-org/SCAIL-2} &
      Official MotionPair-60K training set & LoRA fine-tuning on the matched sign-language training set\\
    Wan2.2-Animate & Official checkpoint\newline\texttt{Wan-AI/Wan2.2-Animate-14B} &
      Official Wan2.2-Animate training corpus & LoRA fine-tuning on the matched sign-language training set\\
    SignDiT & \texttt{Wan-AI/Wan2.2-Animate-14B}\newline+ our adapters &
      How2Sign, CSL-Daily, and Phoenix official train splits & Stage~1 LoRA/adapters + Sign-DPO\\
    \bottomrule
  \end{tabular}
  \caption{Baseline provenance and matched sign-language adaptation.}
  \label{tab:baseline_provenance}
\end{table*}

Table~\ref{tab:implementation} lists the settings. SignDiT starts from the Wan2.2-Animate backbone.  The reference-image, text,
VAE, and face pathways remain frozen.  The trainable components are self-attention
LoRA adapters \citep{lora2022} on the $Q/K/V/O$ projections, the 2D and fiber
patchifiers and their zero-initialized output projections
\citep{controlnet2023}, and the SIREN reliability field.
The two conditioning streams are encoded separately by the frozen Wan VAE and
added to the noisy latent tokens after part-wise reliability weighting.  At
initialization the zero projections make the new paths transparent, and the
SIREN output bias is initialized so that both paths have weight close to one.

\subsection{Baseline provenance and matched inference}

Table~\ref{tab:baseline_provenance} records the initialization, original
training source, and sign-language adaptation of every comparison system.
All methods are evaluated on matched $512\times896$, 77-frame clips, using
their official or paper-specified inference recipes. SignMimic uses its official implementation and
checkpoint \citep{signmimic2026}, while SignRefine is our paper-based
reimplementation \citep{signrefine2026}. SCAIL-2 \citep{scail22026} and
Wan2.2-Animate \citep{wananimate2025} start from their official checkpoints and
receive LoRA fine-tuning on the matched sign-language training set.
SignRefine, SCAIL-2, and Wan2.2-Animate are trained for the same number of
optimization steps as SignDiT Stage~1 (40k). For every method trained in our
pipeline, including SignDiT, the checkpoint is selected on the official
validation splits; SignMimic uses its fixed official checkpoint.

\paragraph{Pose preprocessing.}
DWPose detections and SMPL-X fits \citep{dwpose2023,smplx2019} are cached once
and shared by all compatible
methods.  Keypoints are mapped through the exact crop-and-resize transform used
for the video.  The fiber representation contains surface normals, root-relative
depth, and a discrete front-to-back part order; it excludes RGB texture and
silhouette channels.  Left/right labels are retained through horizontal flips.
Clips with failed fits remain in the evaluation set.

\paragraph{Stage 1.}
Stage 1 uses the official How2Sign, CSL-Daily, and Phoenix training splits with
equal dataset sampling probability. We use 77-frame clips sampled at 30 fps. Horizontal flipping is
applied with probability 0.5, with left/right labels swapped accordingly;
spatial crop/scale and color augmentation are applied with probabilities 0.5
and 0.2, respectively. Only official training splits are used: every validation/test clip is
excluded from both training stages. The official splits are clip-disjoint but
not signer-disjoint, so self-reenactment test signers also appear in training,
whereas cross-identity references are unseen synthetic identities. The objective
is the backbone's flow-matching loss; the reliability field receives no direct
target. Training runs for 40k steps. Reference-image and text conditions are
independently dropped with probability 0.05.

\paragraph{Stage 2.}
The frozen Stage-1 checkpoint is the reference policy.  For
$a\in\{\mathrm{HS},\mathrm{LOC},\mathrm{MOV},\mathrm{ORI}\}$, each condition
pair differs only in factor $a$.  Candidate pairs are glosses from WLASL and
MS-ASL \citep{wlasl2020,msasl2019} that differ in meaning and whose forms
differ mainly in factor $a$.  We extract DWPose and SMPL-X for both signs,
align them temporally, normalize skeleton scale, and transplant the local
motion of the counterfactual sign into the original condition: HS replaces
the finger and palm joints; LOC replaces or translates the wrist and contact
position; MOV replaces the hand trajectory; ORI replaces the wrist rotation,
palm normals, and corresponding fiber conditions.  Non-target body joints,
the identity, and frames outside the edited span remain unchanged, and the
full condition sequence is re-rendered.  The accepted and counterfactual conditions
are rendered with identical nuisance variables, and the factor-specific mask
is computed before video generation.  Pairs that an independent verifier
cannot distinguish, or for which both samples receive the same gloss, are
recorded as ties and excluded from the strict-pair loss.
Stage~2 runs for 5k steps.

\begin{table}[t]
  \centering
  \scriptsize
  \setlength{\tabcolsep}{5pt}
  \begin{tabular}{lrrrrr}
    \toprule
    Measure & HS & LOC & MOV & ORI & Total\\
    \midrule
    Candidates & 3{,}587 & 4{,}213 & 5{,}146 & 2{,}381 & 15{,}327\\
    Accepted & 1{,}562 & 2{,}249 & 2{,}873 & 917 & 7{,}601\\
    Ties & 741 & 617 & 794 & 651 & 2{,}803\\
    Uncertain & 629 & 533 & 689 & 426 & 2{,}277\\
    Other rejects & 655 & 814 & 790 & 387 & 2{,}646\\
    Gloss contrasts & 187 & 263 & 347 & 118 & 915\\
    \bottomrule
  \end{tabular}
  \caption{Sign-DPO preference pool by phonological factor: handshape
  (HS), location (LOC), movement (MOV), and orientation (ORI). Counts are
  measured before factor-balanced Stage-2 sampling.}
  \label{tab:dpo_pair_audit}
\end{table}

Both candidates must exceed a calibrated training-verifier confidence of
$0.75$.  An accepted edit changes no non-target coarse factor, changes at most
one non-target fine-grained attribute, and has normalized non-target error at
most $0.08$.  We additionally require at least $0.90$ valid hand/SMPL-X
coverage, normalized keypoint reprojection error at most $0.07$, and a
joint-limit or temporal-jump violation rate at most $0.06$.  Visual quality,
measured by FAST-VQA \citep{fastvqa2022}, must exceed the 15th percentile of
FAST-VQA scores on the corresponding real training distribution.  All acceptance criteria are applied jointly.

Stage~2 first samples the factor uniformly, then a gloss contrast uniformly
within that factor, and finally a video realization of the selected contrast.
The empirical fraction of samples from each factor is required to remain in
$[0.20,0.30]$.  A LOC mask is the union of the hand region and the nearest
body-surface contact locus whenever the hand--body distance is at most $0.20$
of the torso scale; the contact region is dilated by $0.75$ hand widths.  A MOV
mask rasterizes the continuous wrist and principal-fingertip trajectories with
a spatial buffer of $0.75$ hand-box scales, or three cells when constructed
directly on the latent grid, and is temporally dilated by four video frames on
each side.  Preference contrasts are drawn from ASL resources and validated by
fluent ASL signers.

\subsection{Sequence-level DPO advantage}
\label{app:dpo_advantage}

The exact sequence-level DPO advantage for a retained pair is
\begin{equation}
  \begin{aligned}
    A_\theta(Y^+,Y^-;x)
    ={}& \log\frac{\pi_\theta(Y^+\mid x)}
                    {\pi_{\mathrm{ref}}(Y^+\mid x)}\\
      &-\log\frac{\pi_\theta(Y^-\mid x)}
                    {\pi_{\mathrm{ref}}(Y^-\mid x)}.
  \end{aligned}
    \label{eq:dpo_advantage}
\end{equation}
Equation~\ref{eq:flow_dpo_surrogate} is its matched-noise surrogate.
The sign in
Equation~\ref{eq:flow_dpo_surrogate} is chosen so that reducing the preferred
sample's error relative to the reference increases the advantage.

\subsection{Inference and reproducibility}

All methods generate matched $512\times896$, 77-frame clips at 30 fps from
the preprocessed driving clip, and metric computation uses the common resize
protocol in Appendix~\ref{app:metrics}. DWPose and SMPL-X estimates
\citep{dwpose2023,smplx2019} are shared across methods
when compatible with a method's interface. SignDiT samples with DPM++ for 25
steps at a CFG scale of 1.5.

Every method is evaluated with one fixed generation seed per clip and with the
same reference images, text (if used), drivers, frame indices, and crop
transforms. Metrics are computed on losslessly stored frames.

\subsection{Code and data release}
\label{app:release}

We will open-source the complete SignDiT codebase, covering preprocessing,
both training stages, inference, and evaluation, together with configuration
files, evaluation manifests, and random seeds. We will also release the
identity-swapped data produced in this work: the cross-identity videos
generated for How2Sign, CSL-Daily, and Phoenix, together with the 200
synthetic reference identities and the driver--reference assignments of
Appendix~\ref{app:data}. This release is particularly valuable for
low-resolution sources such as Phoenix, whose $210\times260$ broadcast
recordings contain motion blur and compression artifacts; the regenerated
videos keep the original signing content at $512\times896$ and 30 fps.
Because the synthetic identities do not depict dataset participants, the data
can also be shared without exposing signers' faces. We expect this release to
benefit the sign-language community as a resource for training and evaluating
recognition, translation, and production models. Distribution follows each
source dataset's license terms (Appendix~\ref{app:ethics}).

\section{Datasets, Splits, and Evaluation Protocols}
\label{app:data}

Table~\ref{tab:datasets} lists the datasets. The main benchmarks are How2Sign, CSL-Daily, and Phoenix, with results
reported separately for ASL, CSL, and DGS. WLASL and MS-ASL provide the
isolated-ASL word pool \citep{wlasl2020,msasl2019}. We use only resources that
can be legally and reproducibly obtained and do not replace an unavailable
resource after inspecting test performance.

\begin{table}[t]
  \centering
  \scriptsize
  \setlength{\tabcolsep}{2pt}
  \begin{tabular}{llll}
    \toprule
    & Domain / & & Training\\
    Dataset & language & Role & use\\
    \midrule
    How2Sign & Continuous & Primary benchmark; & Official\\
    \citep{how2sign2021} & ASL & ablations & train only\\
    \addlinespace[2pt]
    CSL-Daily & Continuous & Main benchmark & Official\\
    \citep{csldaily2021} & CSL & & train only\\
    \addlinespace[2pt]
    Phoenix & Continuous & Main benchmark & Official\\
    \citep{phoenix14t2018} & DGS & & train only\\
    \addlinespace[2pt]
    WLASL & Isolated & Word library; & Conditions\\
    \citep{wlasl2020} & ASL & preference pairs & only\\
    \addlinespace[2pt]
    MS-ASL & Isolated & Word library; & Conditions\\
    \citep{msasl2019} & ASL & preference pairs & only\\
    \bottomrule
  \end{tabular}
  \caption{Datasets and their roles. Metrics are reported separately for each
  sign language.}
  \label{tab:datasets}
\end{table}

\paragraph{Evaluation scale.}
We evaluate the complete official test splits: 2,322 How2Sign clips, 1,176
CSL-Daily clips, and 642 Phoenix clips. Both self-reenactment and
cross-identity evaluation therefore contain 2,322, 1,176, and 642 units,
respectively. For the fixed 77-frame evaluation windows, each
video-driven protocol contains
178,794/90,552/49,434 generated frames and, using every overlapping 16-frame
window, 143,964/72,912/39,804 FVD windows for How2Sign, CSL-Daily, and Phoenix.
Each generated window is matched one-to-one with a real test window, so
the real and generated sets have equal cardinality. Full-sentence
back-translation uses the continuation protocol below.

FID uses the FID-specific InceptionV3 weights from PyTorch-FID
(``pt\_inception-2015-12-05-6726825d.pth'') and its 2048-D final
average-pooling activations. Real and generated frames are sampled at identical
indices with equal cardinality. FVD uses the Google Research reference
implementation with the TF-Hub \texttt{deepmind/i3d-kinetics-400/1} I3D model
and \texttt{RGB/inception\_i3d/Mean:0} embeddings. Embeddings from all
overlapping 16-frame windows with identical start indices are pooled before one
Fr\'echet computation.

\paragraph{Self-reenactment.}
For continuous signing, a reference frame is drawn from the same source video
but outside the evaluated sentence whenever possible. Each unit is one
full test sentence at 30 fps; sentences longer than 77 frames are generated in
consecutive 77-frame windows, each conditioned on the last frames of the
previous window, following Wan2.2-Animate \citep{wananimate2025}. The 30-fps
resampling preserves duration, so no sentence is truncated or time-compressed,
and all methods and metrics use the same frames.

\paragraph{Cross-identity.}
Each test driver is paired once, using a fixed random seed, with a reference
drawn from a bank of 200 synthetic identities generated with GPT Image 2. These
reference images do not depict dataset participants or named real individuals,
and the same driver--reference pairing is used for every method. Every
identity is generated from one fixed prompt template, in which \texttt{\{PERSON\}}
describes the identity and \texttt{\{COLOUR\}} the colour of the top:
\begin{quote}\small
\emph{Photorealistic studio portrait of \{PERSON\}, facing the camera straight
on, medium shot from above the knees up with headroom, arms hanging down so the
hands are out of frame. Neutral expression, mouth closed, looking into the lens.
Plain fitted \{COLOUR\} long-sleeved crew-neck top, no logo or pattern, black
trousers.}
\end{quote}
Keeping the hands out of frame prevents the reference from supplying a hand
pose, and the plain clothing and neutral expression keep appearance cues
separate from the driven motion. SMPLify-X
adapts body shape to the reference while retaining the driver's pose
\citep{smplx2019}. The alternative SE(3)-normalized front end is reported as a
separate pipeline choice, not selected per example.

\paragraph{Leakage and deduplication.}
To detect overlap between training and test clips, we compare hashes of decoded
frames, visual embeddings, and source IDs.

\section{Metric Definitions and Statistical Analysis}
\label{app:metrics}

Let $\hat{v}$ denote a generated video, $v$ a pixel-aligned target when it
exists, $r$ the reference image, and $d$ the driving pose sequence. SSIM
\citep{ssim2004} and LPIPS \citep{lpips2018} are averaged over aligned
valid frames only. FID \citep{fid2017} uses 2048-D FID-InceptionV3 final-pool
features from the same number of uniformly sampled frames for every method.
FVD \citep{fvd2019} uses official Kinetics-400 I3D embeddings from overlapping
16-frame windows with identical start indices. All videos are resized to the
common evaluation size before feature extraction.

For keypoint type $j$ with evaluator prediction $\hat q_{tj}$ and driver target
$q_{tj}$, hand PCK (H-PCK) at threshold $\tau$ is
\[
 \operatorname{PCK}_{\tau}=
 \frac{\sum_{t,j} a_{tj}\,
 \mathbf{1}[\|\hat q_{tj}-q_{tj}\|_2 < \tau s_t]}
 {\sum_{t,j} a_{tj}},
\]
where $s_t$ is the longer side of the driver hand box and $a_{tj}$ requires a
valid target and evaluator detection. Coverage is
$\sum a_{tj}/\sum\mathbf{1}[q_{tj}\text{ valid}]$; Table~\ref{tab:ablation_c2}
reports it for the reliability ablations.

For fitted palm normals $\hat n_t$ and driver normals $n_t$, angular error is
\[
 \begin{aligned}
 e_{\mathrm{palm}}={}&\frac{1}{|\mathcal V|}
 \sum_{t\in\mathcal V}
 \frac{180}{\pi}\\
 &\arccos\bigl(
 \operatorname{clip}(\hat n_t^{\top} n_t,-1,1)\bigr).
 \end{aligned}
\]
We report left and right hands separately before their macro-average.
Line-of-sight articulation error compares root-relative fitted MANO joint
coordinates projected onto the camera viewing axis, after root and scale
alignment.  Hand--hand occlusion-order accuracy (HH-Occ.) is evaluated only on
frames in which the projected fitted left- and right-hand meshes overlap in the
driver. Let $y_t\in\{L,R\}$ denote the front hand in the driver and
$\hat y_t\in\{L,R\}$ the front hand obtained by refitting the generated frame.
With $\mathcal V_L=\{t:y_t=L\}$ and $\mathcal V_R=\{t:y_t=R\}$, we compute
the balanced accuracy
\[
 \begin{aligned}
 \operatorname{HH\text{-}Occ.}=
 \frac{1}{2}\biggl(
 &\frac{\sum_{t\in\mathcal V_L}\mathbf{1}[\hat y_t=L]}{|\mathcal V_L|}\\
 &+
 \frac{\sum_{t\in\mathcal V_R}\mathbf{1}[\hat y_t=R]}{|\mathcal V_R|}
 \biggr).
 \end{aligned}
\]
Thus, always predicting the same ordering scores $0.5$, whereas reproducing
every valid driver ordering scores $1.0$. Frames with invalid fits or an
ambiguous driver depth ordering are excluded. The minimum projected-overlap area
and depth-tie tolerance are fixed on the training split.
H-PCK, palm error, and HH-Occ. as defined here rely on DWPose and
SMPL-X/MANO refitting, which also produce \methodname{}'s conditioning.
Appendix~\ref{app:indep_metrics} recomputes them on How2Sign with evaluators
that play no part in that conditioning.

\begin{table*}[t]
  \centering
  \scriptsize
  \begin{tabular}{lrrrrrr}
    \toprule
    Variant & FVD $\downarrow$ & H-PCK $\uparrow$ & Palm $\downarrow$ & Depth $\downarrow$ & HH-Occ. $\uparrow$ & BLEU-4 $\uparrow$\\
    \midrule
    2D only & 604 & 0.47 & 29 & 0.28 & 0.64 & 8.27 \\
    Fiber only & 620 & 0.39 & 11 & 0.13 & 0.78 & 8.03 \\
    2D + full SMPL-X rendering & 401 & 0.51 & 19 & 0.20 & 0.69 & 9.04 \\
    2D + render + normal + depth & 355 & 0.52 & 12 & 0.14 & 0.77 & 9.43 \\
    2D + fiber maps & 305 & 0.52 & 7 & 0.09 & 0.91 & 9.88 \\
    $-$ occlusion-order map & 340 & 0.52 & 9 & 0.10 & 0.64 & 8.62 \\
    $-$ normal map & 380 & 0.48 & 19 & 0.10 & 0.85 & 9.21 \\
    $-$ relative-depth map & 355 & 0.52 & 10 & 0.20 & 0.80 & 8.47 \\
    \bottomrule
  \end{tabular}
  \caption{C1: representation supplied to the second conditioning path.
  Rows marked $-$ remove one channel from the fiber maps.}
  \label{tab:ablation_c1}
\end{table*}

Hand-region temporal flicker is the variance of motion-compensated residuals
between adjacent frames inside the union of driver hand masks.  Boundary
flicker uses the same definition in a $\pm4$-frame window around a stitch.
Identity consistency is the mean adjacent-segment cosine similarity of
full-body DINO features \citep{dino2021}; ArcFace \citep{arcface2019} is
reported only when a face detector succeeds.

Semantic metrics are computed by frozen judges that never train SignDiT.
Text BLEU-4 uses the official reference translations and
tokenization \citep{bleu2002}. Minimal-pair discrimination counts a pair as correct only when
the judge assigns each output to its corresponding gloss; the judge and
train/test contrast separation are specified in Appendix~\ref{app:mp_protocol}. Back-translation
in Table~\ref{tab:backtranslation} uses the self-reenactment clips of
Table~\ref{tab:main_fidelity}(a).

Primary comparisons and metrics are declared before reading results. Automatic
metrics are reported as point estimates on fixed test clips and shared
per-clip generation seeds; Appendix~\ref{app:uncertainty} adds
paired-bootstrap intervals over test clips and the spread over generation
seeds. Human intervals follow the endpoint-specific
procedures reported in Appendix~\ref{app:human_protocol}.

\section{Complete Component Ablations}
\label{app:full_ablations}

\begin{table}[!b]
  \centering
  \scriptsize
  \setlength{\tabcolsep}{2pt}
  \begin{tabular}{@{}lrrrrrr@{}}
    \toprule
    & & H- & & Gate & BLEU- & Cover-\\
    Variant & FVD $\downarrow$ & PCK $\uparrow$ & Flicker $\downarrow$ & TV $\downarrow$ & 4 $\uparrow$ & age\\
    \midrule
    No reliability gate & 333 & 0.50 & 0.021 & --- & 9.82 & 0.93\\
    Keypoint-confidence & & & & & & \\
    \quad hard mask & 352 & 0.50 & 0.033 & 0.090 & 9.36 & 0.91\\
    Independent & & & & & & \\
    \quad per-frame MLP & 312 & 0.49 & 0.027 & 0.052 & 9.51 & 0.94\\
    SIREN reliability field & \stageonefvd & \stageonepck & 0.012 & 0.014 & \stageonebleu & 0.96\\
    SIREN, symmetric gates & 312 & 0.51 & 0.016 & 0.017 & 9.84 & 0.95\\
    \bottomrule
  \end{tabular}
  \caption{C2: reliability injection with C1 fixed. Gate TV is the temporal
  total variation of the predicted part weights; Coverage is valid DWPose
  hand-keypoint coverage.}
  \label{tab:ablation_c2}
\end{table}

\begin{table}[!t]
  \centering
  \scriptsize
  \setlength{\tabcolsep}{2pt}
  \begin{tabular}{lrrrrr}
    \toprule
    & & H- & BLEU- & MP & \\
    Variant & FVD $\downarrow$ & PCK $\uparrow$ & 4 $\uparrow$ & acc. $\uparrow$ & Disp. $\uparrow$\\
    \midrule
    Stage 1 only & \stageonefvd & \stageonepck & \stageonebleu & 0.63 & ---\\
    Vanilla Diffusion-DPO & 310 & 0.50 & 10.17 & 0.70 & $-0.14$\\
    Local random-mask DPO & 298 & 0.52 & 10.52 & 0.66 & $-0.01$\\
    Degraded-hand negatives & 295 & 0.50 & 10.58 & 0.67 & $-0.02$\\
    Hand-region implicit alignment & 290 & 0.47 & 10.64 & 0.71 & 0.01\\
    Sign-DPO $-$ factorization & 285 & 0.52 & 10.71 & 0.74 & 0.08\\
    Sign-DPO $-$ semantic margin & 280 & 0.49 & 10.86 & 0.76 & 0.09\\
    Sign-DPO, retain ties & 290 & 0.52 & 10.69 & 0.73 & 0.04\\
    Sign-DPO & 272 & 0.52 & \finalhowtwobleu & 0.79 & 0.14\\
    \bottomrule
  \end{tabular}
  \caption{C3: preference optimization with C1+C2 fixed. Disp. is normalized chosen-sample likelihood displacement relative
  to the Stage-1 reference, with higher values indicating stronger preference.
  ``Retain ties'' trains tied pairs as ordinary pairs, preferring the
  original-gloss video with zero semantic margin.}
  \label{tab:ablation_c3}
\end{table}

\begin{table}[!b]
  \centering
  \scriptsize
  \setlength{\tabcolsep}{5pt}
  \begin{tabular}{lrrrr}
    \toprule
    & Stage-1 & Degraded- & Sign-DPO & \\
    Dataset & BLEU-4 & hand DPO & BLEU-4 & $\Delta$\\
    \midrule
    How2Sign & \stageonebleu & 10.58 & \finalhowtwobleu & $+1.42$\\
    CSL-Daily & 25.71 & 26.33 & \finalcslbleu & $+1.42$\\
    Phoenix & 24.08 & 25.29 & \finalphoenixbleu & $+3.56$\\
    \bottomrule
  \end{tabular}
  \caption{Per-language effect of Sign-DPO using the same Stage-1 checkpoint,
  test clips, and language-matched judge. This isolates Stage~2 from the
  complete-system comparison in Table~\ref{tab:backtranslation}.
  Degraded-hand DPO is the generic hand-quality control of
  Table~\ref{tab:ablation_c3}; $\Delta$ is Sign-DPO minus Stage~1.}
  \label{tab:stage2_by_language}
\end{table}

\begin{table*}[t]
  \centering
  \scriptsize
  \resizebox{\linewidth}{!}{%
  \begin{tabular}{lrrrrrrlr}
    \toprule
    Baseline & Participants & Trials / participant & Included trials & Prefer SignDiT & Tie & Prefer baseline & Trial-level 95\% CI & Break-even $\rho$\\
    \midrule
    SignMimic & 8 & 30 & 240 & 94\% & 5\% & 1\% & [90, 96]\% & none\\
    SignRefine & 8 & 30 & 240 & 85\% & 8\% & 7\% & [80, 89]\% & none\\
    SCAIL-2 & 8 & 30 & 240 & 78\% & 14\% & 8\% & [72, 83]\% & 0.64\\
    Wan2.2-Animate & 8 & 30 & 240 & 76\% & 16\% & 8\% & [70, 81]\% & 0.55\\
    \bottomrule
  \end{tabular}}
  \caption{Cross-identity pairwise preference from eight native ASL signers. Each trial
  records preference for SignDiT, a tie, or preference for the baseline.
  Trial-level CI is the Wilson score interval for the SignDiT-preference
  rate, which treats trials as independent. Break-even $\rho$ is the
  within-participant correlation at which the design-effect-adjusted lower
  bound reaches 50\%; ``none'' means it stays above 50\% for every
  $\rho\in[0,1]$.}
  \label{tab:human_preference}
\end{table*}

\begin{table*}[t]
  \centering
  \scriptsize
  \resizebox{\linewidth}{!}{%
  \begin{tabular}{lrrrrl}
    \toprule
    Endpoint & Participants & Trials / participant & Included trials & Estimate & Trial-level 95\% CI\\
    \midrule
    Isolated-sign accuracy & 8 & 40 & 320 & 88\% & [84, 91]\%\\
    Sentence comprehension & 8 & 20 & 160 & 85\% & [79, 90]\%\\
    Stitched-sentence naturalness & 8 & 20 & 160 & 4.3 / 5 & --\\
    \bottomrule
  \end{tabular}}
  \caption{SignDiT human intelligibility and naturalness outcomes. Isolated
  signs use free responses; intervals are trial-level Wilson intervals;
  naturalness is the SignDiT mean rating.}
  \label{tab:human_secondary}
\end{table*}

All component ablations use the same How2Sign self-reenactment clips,
training seed, and per-clip generation seeds. C1 is an independently trained
matched sweep that holds the default SIREN architecture fixed while varying
the conditioning representation. C2 fixes the selected fiber representation
and independently compares reliability mechanisms. C3 starts from the selected
C2 SIREN checkpoint, so its Stage-1 row matches the C2 SIREN row exactly.
Stage-1 ablations are compared before preference optimization. We
report both the component's direct metric and guardrail metrics.
The selected configuration appears in two separate training runs, the
C1 fiber-map row and the C2 SIREN row, which differ by 4 FVD, 0.02 H-PCK
and 0.15 BLEU-4. Table~\ref{tab:bootstrap} reports paired-bootstrap intervals
for the key contrasts discussed in Section~\ref{sec:ablations}.
The 2D-only, full-render, and additive render/normal/depth variants adopt the
conditioning inputs of Wan2.2-Animate \citep{wananimate2025}, RealisDance-DiT
\citep{realisdance2025}, and Champ \citep{champ2024}, respectively.
The keypoint-confidence hard mask is modeled on MimicMotion \citep{mimicmotion2024}.
The preference variants are modeled on Diffusion-DPO \citep{diffusiondpo2023},
LocalDPO \citep{localdpo2026}, SCAIL-2 \citep{scail22026}, and IPA
\citep{ipa2026}, respectively.
Each variant replaces only the named component inside the SignDiT pipeline,
keeping its adapters, training budget, and remaining components, so the
variants isolate that component rather than reproduce the complete systems in
Table~\ref{tab:main_fidelity}.
In C1, each fiber channel carries its own cue: removing depth costs the
most BLEU-4, removing normals the most FVD and palm accuracy, and removing
occlusion order the most occlusion accuracy (Table~\ref{tab:ablation_c1}).

\section{Semantic-Judge Validation}
\label{app:judges}

The verifier used to construct or filter preference pairs is disjoint from all
evaluation judges. The training verifier is Uni-Sign
\citep{unisign2025}, using its official release. Evaluation judges
are selected from official releases that provide source code, a downloadable
trained checkpoint, and an executable evaluation path as of September 19,
2026. Under this reproducibility constraint, we use SpaMo for How2Sign
\citep{spamo2025}
and the official CV-SLT checkpoints for Phoenix and CSL-Daily
\citep{cvslt2024}.
We run each checkpoint on generated and real videos of the same test clips
using identical preprocessing, decoding, tokenization, and BLEU computation.
The resulting real-video BLEU-4 scores are 13.28 on How2Sign, 27.43 on
Phoenix, and 28.79 on CSL-Daily. Phoenix source videos are low-resolution
($210\times260$) broadcast recordings with visible motion blur and compression
artifacts during fast hand movements. The Phoenix difference between
\methodname{} and real video ($+0.21$ BLEU-4) has a paired-bootstrap 95\%
interval of $[-0.91,+1.33]$, indicating no statistically significant
difference under this protocol. To control resolution and compression,
we downsample the generated Phoenix videos to
$210\times260$ and re-compress them with H.264 at the source bitrate before
back-translation: \methodname{} scores 27.09 (27.64 before), below the
27.43 of real video, and SCAIL-2 23.64 (23.85 before). The margin remains 3.45 BLEU-4, compared
with 3.79 before degradation. All four baselines output $512\times896$ video and score
18.63--23.85, well below real video. Paper-only systems and repositories
without released inference weights are not used, irrespective of reported
leaderboard score. A judge
is not used outside the language and label set on which it was calibrated.

All Sign-DPO preference pairs are constructed from ASL resources, yet
Table~\ref{tab:stage2_by_language} shows gains in all three languages. The four
optimized manual parameters are shared across sign languages
\citep{brentari1999,sandler2006}, which is consistent with the hand-localized
preference signal transferring beyond the ASL lexicon. Relative to Stage~1,
BLEU-4 rises by 14.2\% on How2Sign, 14.8\% on Phoenix, and 5.5\% on CSL-Daily.
The degraded-hand preference control, targeting generic hand quality,
recovers less than half of the Sign-DPO gain in every language and reaches
0.67 minimal-pair accuracy, compared with 0.79 for Sign-DPO
(Table~\ref{tab:ablation_c3}). These comparisons support the value of
phonological counterfactuals beyond this generic hand-quality objective.

\section{IRB-Approved Human-Subject Study}
\label{app:human_protocol}

\begin{figure*}[t]
  \centering
  \includegraphics[width=0.9\linewidth]{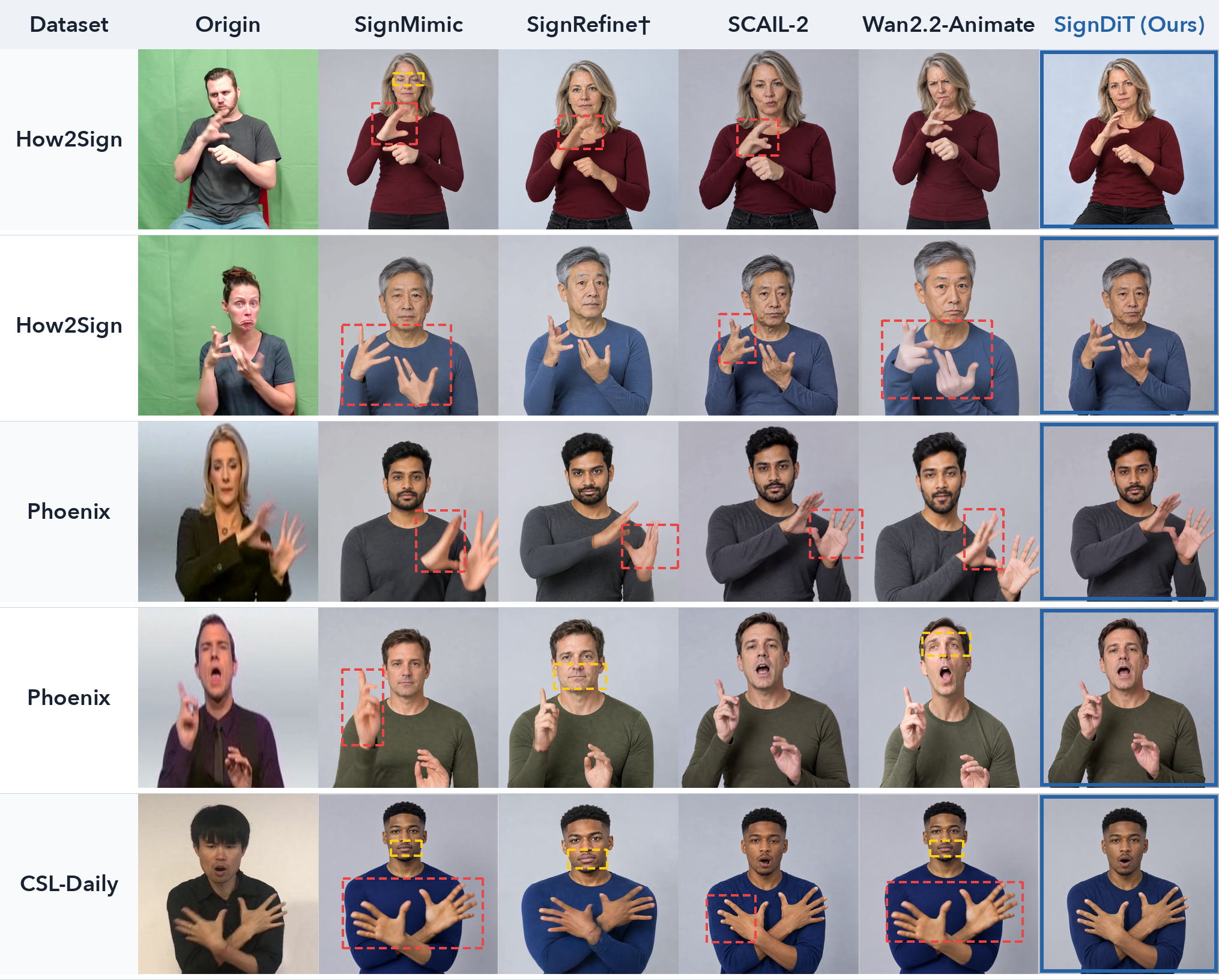}
  \caption{Aligned qualitative comparison across How2Sign, CSL-Daily, and
  Phoenix. Rows share driver timing; dashed boxes mark hand (red) and face
  (yellow) errors, and blue borders mark \methodname{}.}
  \label{fig:qualitative_full}
\end{figure*}

The study received Institutional Review Board approval before recruitment. We
recruited and compensated eight native ASL signers as evaluators, and all provided
informed consent.

\paragraph{Tasks.}
Each participant completed four tasks; all stimuli were ASL and were sampled
at random rather than hand-picked. \emph{Isolated-sign recognition} showed 40
SignDiT videos of isolated WLASL signs \citep{wlasl2020}; participants reported
the gloss as a free response, without candidate options; a response counted as
correct only if it matched the target gloss. \emph{Sentence comprehension} showed 20 generated SignDiT sentences
and asked participants whether they understood the meaning. Both tasks used
SignDiT videos only, without a real-video reference. \emph{Naturalness} used 20 of the 50 composed sequences in
Table~\ref{tab:stitching_main}; each sequence was rendered by all five
composition methods, and participants rated each rendering from 1 to 5 by
whether one person appeared to sign the full sentence naturally.
\emph{Pairwise preference} presented 30 matched SignDiT--baseline pairs per
baseline and recorded SignDiT / Tie / baseline preference. Participants were
instructed to judge sign correctness first and to use visual quality only when
both videos were equally correct. Pairs used the cross-identity protocol on
How2Sign test clips, with the same driver and reference for both videos; no pair was shown to more than one
participant, and no participant saw the same source clip in comparisons
against different baselines. All tasks were blinded: method names were never
shown, trial order was randomized, and left/right placement in pairwise trials
was randomized.

\begin{figure*}[t]
  \centering
  \includegraphics[width=\linewidth]{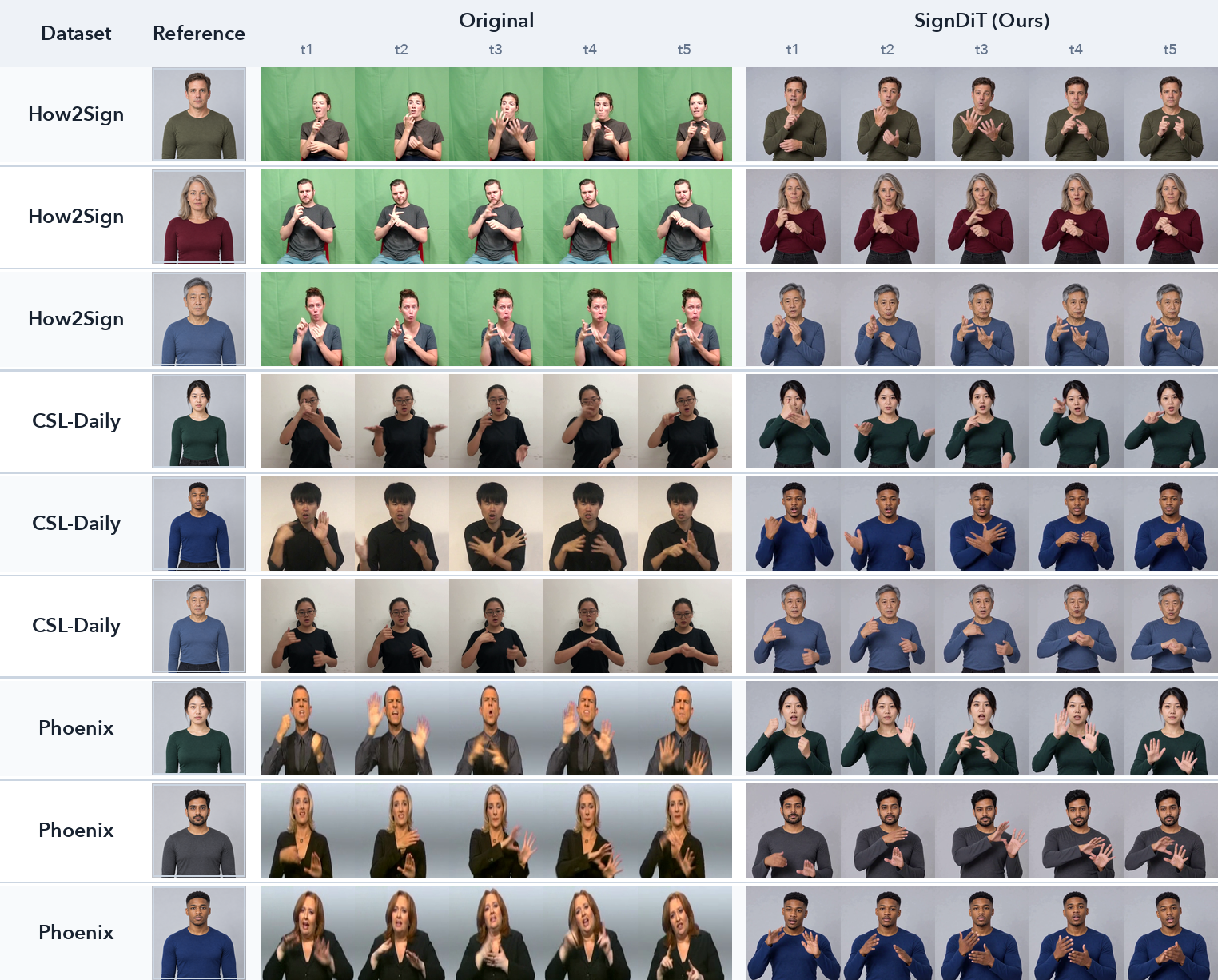}
  \caption{Temporal qualitative results on How2Sign, CSL-Daily, and
  Phoenix. Each row shows one reference image, five original frames, and
  the corresponding time-aligned SignDiT outputs.}
  \label{fig:more_cross}
\end{figure*}

\paragraph{Analysis.}
Trials are nested within eight participants. Exact video pairs were not
repeated across participants, which removes clustering by identical pair; to
account for within-participant dependence, we assess the preference results
under a design effect
$1+(m-1)\rho$, where $m=30$ trials per participant and $\rho$ is the
within-participant correlation; the effective sample size is
$240/(1+29\rho)$, and break-even values use the reported percentages under an
exchangeable within-participant correlation model. Against SignMimic and SignRefine, the adjusted
lower bound remains above 50\% even at $\rho=1$, where the effective sample size
equals the number of participants. Against SCAIL-2 and Wan2.2-Animate, it falls to 50\% only when
$\rho$ exceeds 0.64 and 0.55, respectively. At $\rho=0.2$, the SignDiT
preference intervals are [81, 98]\%, [70, 93]\%, [62, 89]\%, and [60, 87]\%.
No sessions or trials were excluded: all eight participants contributed
every trial counted in Tables~\ref{tab:human_preference}
and~\ref{tab:human_secondary}.

\section{Word-Library-Based Sign Composition}
\label{app:stitching}

We construct an ASL motion library
$\mathcal L=\{(g_i,P_i)\}_{i=1}^{N}$ from gloss-labeled isolated-sign videos in
WLASL and MS-ASL \citep{wlasl2020,msasl2019}, where $g_i$ is a lexical gloss
and $P_i$ its extracted pose
sequence. The curated vocabulary retains entries with stable pose extraction,
clear lexical labels, and signer-validated variants. We then create 50
three-to-six-gloss sequences from this vocabulary and validate their lexical
content with fluent ASL signers. The released manifest records glosses,
candidate clips, selected clips, signers, and normalization parameters.

For each requested gloss, deterministic retrieval selects a pose clip from
$\mathcal L$. DWPose and SMPL-X \citep{dwpose2023,smplx2019} supply projected
and fiber conditions; root
motion, body scale, and coordinate frames are canonicalized to the target
avatar. Adjacent lexical motions are joined with fixed-duration pose-space
transitions, and the complete sequence is rendered in one pass from a single
reference image.

\citet{motionchoreographer2025} also compose signs from a lexicon of pose, hand,
and 3D body motion. They learn the transitions between signs and render with a
backend that weights these modalities through a gating module. Our composition
uses fixed-duration transitions, and our renderer weights the 2D and fiber paths
by body part and time and is aligned with phonological preference pairs.

\section{Additional Qualitative Results}
\label{app:qualitative}

Figure~\ref{fig:qualitative_full} gives the complete five-case comparison of
Figure~\ref{fig:qualitative_main}.
Figure~\ref{fig:more_cross} shows nine sequences: three each from How2Sign,
CSL-Daily, and Phoenix. Each row contains a reference identity, five
original frames, and the corresponding time-aligned SignDiT outputs.

\section{Ethics, Data Governance, and Intended Use}
\label{app:ethics}

\begin{table*}[t]
  \centering
  \scriptsize
  \setlength{\tabcolsep}{4pt}
  \begin{tabular}{p{0.17\linewidth}p{0.54\linewidth}p{0.22\linewidth}}
    \toprule
    Symbol & Meaning & Label in Figure~\ref{fig:architecture}\\
    \midrule
    $I^{\mathrm{ref}}$, $q$ & Reference image; fixed neutral prompt & Reference $I^{\mathrm{ref}}$; prompt $q$\\
    $p_f$, $s_f$ & 2D keypoints and fitted 3D body state of frame $f$ & keypoints $p$; 3D fit $s$\\
    $\Pi$ & Camera projection from 3D states to 2D keypoints & ---\\
    $B(p)$ & Skeleton raster, input of the 2D path & skeleton raster $B(p)$\\
    $\phi=[N,D^{\mathrm{rel}},O]$ & Fiber maps (fiber-path input): normal, root-relative depth, occlusion order & fiber maps $\phi$\\
    $E_{\mathrm{vae}}$ & Frozen video VAE encoder & VAE (frozen)\\
    $P_{2\mathrm D},Z_{2\mathrm D}$; $P_{\phi},Z_{\phi}$ & Patchifier and zero-initialized projection of each path (condition adapter) & $P_{2\mathrm D},Z_{2\mathrm D}$; $P_{\phi},Z_{\phi}$\\
    $C^{2\mathrm D}$, $C^{\phi}$ & Conditioning-token grids of the two paths & 2D tokens; fiber tokens\\
    $\widetilde C^{2\mathrm D}$, $\widetilde C^{\phi}$ & Tokens after reliability gating & gated 2D / fiber tokens\\
    $H_t$, $H_t^{\mathrm{in}}$ & Noise tokens; input of the first DiT block after additive injection & noise tokens $H_t$\\
    $\tau$, $t$ & Video time in $[0,1]$; diffusion time & $\tau$\\
    $k\in\mathcal K$ & Body part: body, left hand, right hand & part $k$\\
    $u_k(\tau)$ & Reliability statistics: 2D confidence, 3D fitting residual, motion & inputs $u_k(\tau)$\\
    $g_\eta$ & SIREN reliability field (SRF) & SRF\\
    $w^{2\mathrm D}_k(\tau)$, $w^{\phi}_k(\tau)$ & Reliability weights of the two paths & same\\
    $M_{k,f}$ & Soft part masks at latent resolution & part masks $M_k$\\
    $a\in\mathcal A$ & Factor: handshape HS, location LOC, movement MOV, orientation ORI & selected factor $a$\\
    $x$, $x^{(a)}$ & Target condition; counterfactual condition with factor $a$ edited & $x$, $x^{(a)}$\\
    $Y^+$, $Y^-$ & Preferred sample and counterfactual sample of a matched pair & $Y^+$, $Y^-$\\
    $\pi_\theta$, $\pi_{\mathrm{ref}}$ & Trained policy; frozen Stage-1 reference policy & trainable $\pi_\theta$; frozen $\pi_{\mathrm{ref}}$\\
    $V$ & Frozen sign-recognition verifier, used in training only & Verifier $V$\\
    $\delta_a$ & Semantic margin from the verifier & margin $\delta_a$\\
    $M_a=S_a\otimes T_a$ & Localized mask: edited part region and edited frames & localized mask $M_a$\\
    \midrule
    C1, C2, C3 & Conditioning representation; reliability field; preference optimization & circled tags\\
    DPO, MP & Direct preference optimization; minimal pair & ---\\
    H-PCK, HH-Occ. & Hand PCK@0.05; hand--hand occlusion-order accuracy & ---\\
    \bottomrule
  \end{tabular}
  \caption{Symbols and abbreviations, with the corresponding label in
  Figure~\ref{fig:architecture}.}
  \label{tab:notation}
\end{table*}

Sign-language video is not merely generic human-motion footage: it can contain
faces, biometric cues, disability or language-community information, and
linguistic content.  We use each dataset only under its license and consent
terms, document whether derivative pose data may be stored or shared, and do not
redistribute source video through our manifests.  Public release will contain
source identifiers or hashes only where permitted.  Requests for removal will
be propagated to cached poses, preference pairs, and generated examples.

Official training and test splits remain clip-disjoint, and no test clip enters
either training stage. Cross-identity references use synthetic identities that
do not depict dataset participants or named real individuals. Access to
identifiable raw videos and face embeddings is restricted to approved
researchers; derived biometric embeddings are used only transiently for
evaluation and are deleted according to the data-management schedule. Logs
and qualitative figures are checked for names, faces not
covered by the source consent, filesystem paths, and other identifying metadata.
Demographic performance is reported only for consented, sufficiently large
groups and never from automatic sensitive-attribute inference.

The system may support accessible content creation, avatar-based communication,
and data augmentation, but it may also generate a fluent-looking person signing
incorrect, offensive, or falsely attributed content.  Visual realism must not
be taken as linguistic validity.  We will release a model card documenting
supported sign languages, known failure modes (especially non-manual markers),
intended research use, and prohibited impersonation or deceptive deployment.
Generated demonstrations will be labeled as synthetic and will not mimic an
identifiable person without authorization.  High-stakes communication,
translation, education, or medical/legal use requires review by qualified Deaf
or fluent signers.

The completed human study followed the safeguards in
Appendix~\ref{app:human_protocol}; all reported results were collected after IRB
approval and informed consent. Community expertise is treated as substantive
evaluation expertise rather than as a post-hoc preference check.

%% file: sections/appendix_additional.tex
\section{Additional Analyses}
\label{app:revision}

This appendix collects the notation table and the additional analyses
referenced from Sections~\ref{sec:method} and~\ref{sec:experiments}.

\subsection{Notation}
\label{app:notation}
Table~\ref{tab:notation} lists the symbols and abbreviations.

\subsection{Estimator-independent hand metrics}
\label{app:indep_metrics}

In Table~\ref{tab:main_fidelity}, H-PCK is computed with DWPose and the palm
and occlusion metrics by refitting SMPL-X/MANO, with the driver's estimate
from the same tools as target. These estimators also produce \methodname{}'s
conditioning, so the three metrics partly measure agreement with the
conditioning signal. We recompute them on How2Sign with evaluators that
play no part in this conditioning, and take the target from the real video.
Wan-Animate, our backbone and one of the baselines, originally extracts its
skeletons with ViTPose \citep{wananimate2025}; our 2D path uses DWPose.

\textbf{H-PCK$^{\ast}$} uses ViTPose-H WholeBody keypoints
\citep{vitpose2022} on generated and real frames, with the threshold of
Appendix~\ref{app:metrics}. \textbf{Palm$^{\ast}$} uses WiLoR hand
reconstructions \citep{wilor2025}, using a separate MANO-based reconstruction
pipeline with its own hand detector: the
palm normal is the cross product of the wrist-to-index-base and
wrist-to-little-finger-base vectors, with the sign flipped for the left hand,
and the error is the angle between generated and real normals,
macro-averaged over hands. \textbf{HH-Occ.$^{\ast}$} uses the same WiLoR
reconstructions to estimate front-to-back ordering: on
frames in which the two hand boxes overlap in the real video, the front hand
is the one whose reconstructed joints have the smaller mean camera-space
depth, frames with a real-video depth gap below 3\,cm are excluded as
ambiguous, and we report the balanced accuracy of the generated ordering
against the real one. Errors are computed on frames in which
both hands are detected for every method; Det. is the fraction of frames with
both hands detected. Self-reenactment compares against the source video and
cross-identity against the driver's real video.

On real video, SMPL-X and WiLoR palm normals differ by 9.0$^\circ$,
quantifying the sensitivity of estimated orientation to the reconstruction
pipeline. Table~\ref{tab:indep} reports the results for both protocols.

\subsection{Single-source pose inputs and inference cost}
\label{app:single_source}

\methodname{} accepts an SMPL-X sequence as its single pose source,
an input configuration for pose libraries or upstream models that output
SMPL-X sequences. On the How2Sign test clips, we evaluate both
video-fitted and text-generated poses with the same final renderer and
no renderer retraining:
(i) the skeleton raster $B(p)$ is drawn from the projected SMPL-X joints
instead of DWPose keypoints; (ii) the confidence $c^{2\mathrm D}_k$ is set to
one and the residual $r^{\phi}_k$ to zero, while the motion magnitude $m_k$
is still computed from the pose; (iii) both changes together; (iv) the
configuration of (iii), with the SMPL-X sequence generated from the sentence
text by SOKE \citep{soke2025} instead of fitted to the video.

\begin{table}[!ht]
  \centering
  \scriptsize
  \setlength{\tabcolsep}{3pt}
  \begin{tabular}{lrrr}
    \toprule
    Inputs & FVD $\downarrow$ & H-PCK $\uparrow$ & BLEU-4 $\uparrow$\\
    \midrule
    Default: DWPose 2D path, & & & \\
    \quad estimated diagnostics & 272 & 0.52 & \finalhowtwobleu\\
    (i) 2D path from projected & & & \\
    \quad SMPL-X joints & 296 & 0.480 & 11.07\\
    (ii) Constant reliability inputs & 293 & 0.513 & 11.28\\
    (iii) Both & 344 & 0.478 & 10.68\\
    (iv) Text-generated SMPL-X & & & \\
    \quad sequence (SOKE; \citealp{soke2025}) & 383 & \textemdash & 7.82\\
    \midrule
    Best baseline value per metric & 468 & 0.49 & 8.23\\
    \bottomrule
  \end{tabular}
  \caption{Single-source inputs on the How2Sign test clips, without
  renderer retraining. The last row gives the best value reached by any baseline on
  each metric; all baselines use video-fitted poses. Row (iv) has no
  frame-aligned real video, so H-PCK is not defined.}
  \label{tab:single_source}
\end{table}

\paragraph{Text-generated poses.}
SOKE generates SMPL-X sequences from the test sentence texts, paired with
the same reference images as in self-reenactment. The SOKE
generator weights are not released, so we train the generator with the
official code and configuration and the released tokenizer. The final
renderer achieves 383 FVD against the real test videos and 7.82 BLEU-4
against the sentence references. This setting includes upstream generation
error, whereas the video-driven baselines use fitted poses: FVD stays below
every baseline (468--913), and BLEU-4 lies within the baseline range
(6.41--8.23), above SignMimic and SCAIL-2 and 0.41 below the best baseline. H-PCK requires a
frame-aligned motion target and is omitted for row (iv).

\paragraph{Projected poses and diagnostics.}
With video-fitted SMPL-X and constant diagnostics (row (iii)),
\methodname{} loses 0.77 BLEU-4 and remains ahead of every baseline on FVD
and BLEU-4. H-PCK in rows (i) and (iii) is 0.480 and 0.478, below
SignRefine (0.492) and above the other baselines (0.384--0.471). Its target
is the driver's DWPose keypoints, which these rows no longer receive.
The paths encode projected motion and additional 3D cues; with constant
diagnostics, the SRF uses motion magnitude for part- and time-dependent
weighting.

\paragraph{Cost.}
Conditioning tokens are added to the existing latent tokens
(Equation~\ref{eq:additive_injection}), so the DiT processes as many tokens
as Wan2.2-Animate. On one H100, sampling a 77-frame clip with 25 steps takes
1.04$\times$ the time of Wan2.2-Animate. Preprocessing a driving
video takes 0.043\,s per frame for DWPose and 0.66\,s per
frame for SMPL-X fitting. Supplying an SMPL-X sequence directly bypasses
these two preprocessing stages. Pair generation and the verifier
are used in training only.

\subsection{Statistical uncertainty}
\label{app:uncertainty}

\paragraph{Paired bootstrap over test clips.}
We draw 10,000 paired resamples of the test
clips and report the 95\% interval of each difference; FVD recomputes the
Fr\'echet distance in every resample. Table~\ref{tab:bootstrap} lists the
contrasts discussed in the main text.

\begin{table}[!ht]
  \centering
  \scriptsize
  \setlength{\tabcolsep}{2pt}
  \begin{tabular}{llrr}
    \toprule
    Contrast & Metric & Difference & 95\% interval\\
    \midrule
    \methodname{} $-$ strongest & & & \\
    \quad baseline & BLEU-4 & $+3.22$ & $[+2.45,+3.85]$\\
    Sign-DPO $-$ Stage~1 & BLEU-4 & $+1.42$ & $[+0.88,+1.93]$\\
    Sign-DPO $-$ Stage~1 & FVD & $-29$ & $[-41.5,-14.5]$\\
    Fiber maps $-$ full render & BLEU-4 & $+0.84$ & $[+0.31,+1.37]$\\
    SIREN field $-$ no gate & Hand flicker & $-0.009$ & $[-0.0107,-0.0071]$\\
    SIREN field $-$ no gate & FVD & $-32$ & $[-44.9,-17.6]$\\
    SIREN field $-$ no gate & BLEU-4 & $+0.21$ & $[-0.22,+0.68]$\\
    \bottomrule
  \end{tabular}
  \caption{Paired-bootstrap 95\% intervals on How2Sign self-reenactment
  (10,000 resamples over test clips).}
  \label{tab:bootstrap}
\end{table}

The intervals support improvements over the strongest BLEU-4 baseline,
Stage~1, and the full-render representation. For the reliability field,
the hand-flicker and FVD difference intervals exclude zero; the BLEU-4
difference interval spans zero.

\paragraph{Generation seeds.}
Table~\ref{tab:seeds} repeats How2Sign self-reenactment with three sampling
seeds for the fixed \methodname{} checkpoint. The standard deviations are
smaller than the corresponding margins over the strongest baselines in
Tables~\ref{tab:main_fidelity} and~\ref{tab:backtranslation}. The bootstrap
and sampling-seed analyses characterize test-clip uncertainty and generation
variability, respectively.

\begin{table}[!ht]
  \centering
  \scriptsize
  \setlength{\tabcolsep}{6pt}
  \begin{tabular}{lrrr}
    \toprule
    Method & FVD $\downarrow$ & H-PCK $\uparrow$ & BLEU-4 $\uparrow$\\
    \midrule
    \methodname{} & 272.6 $\pm$ 4.0 & 0.517 $\pm$ 0.003 & 11.52 $\pm$ 0.09\\
    \bottomrule
  \end{tabular}
  \caption{\methodname{} over three generation seeds on How2Sign
  self-reenactment (mean $\pm$ standard deviation).}
  \label{tab:seeds}
\end{table}

\subsection{Isolated-sign supervision and continuous signing}
\label{app:coarticulation}

Sign-DPO pairs are built from isolated signs (WLASL, MS-ASL), whereas all
three main benchmarks contain continuous signing, in which neighbouring signs influence
each other's handshape and location (co-articulation). Stage~2 initializes from the model
trained on continuous signing and uses a preference objective localized to
the edited hand region and frames (Section~\ref{sec:sign_dpo}). The
objective compares the trainable policy with the frozen Stage-1 reference,
using 5k updates at a learning rate of $10^{-5}$.

Table~\ref{tab:coarticulation} adds two direct checks. First, we render the
50 composed sequences of Table~\ref{tab:stitching_main} with the Stage-1
model and with the final model, and compare flicker within $\pm4$ frames of
each synthetic sign-to-sign join. Second, we split the natural continuous
How2Sign test sentences into length terciles. Boundary flicker decreases
from 0.0113 to 0.010 in the composed sequences, and BLEU-4 gains persist
across all three sentence-length groups.

\begin{table}[!ht]
  \centering
  \scriptsize
  \setlength{\tabcolsep}{3pt}
  \begin{tabular}{lrr}
    \toprule
    Measure & Stage~1 & Sign-DPO\\
    \midrule
    Boundary flicker $\downarrow$ (composed) & 0.0113 & 0.010\\
    BLEU-4 $\uparrow$ (composed) & 8.55 & 9.0\\
    \midrule
    BLEU-4 gain, short sentences & --- & $+$1.22\\
    BLEU-4 gain, medium sentences & --- & $+$1.47\\
    BLEU-4 gain, long sentences & --- & $+$1.10\\
    \bottomrule
  \end{tabular}
  \caption{Effect of Sign-DPO at sign-to-sign boundaries (50 composed ASL
  sequences) and by sentence length (How2Sign test terciles).}
  \label{tab:coarticulation}
\end{table}

\subsection{Kinematic continuity of counterfactual conditions}
\label{app:continuity}

Transplanting the local motion of another sign can create a discontinuity at
the boundary of the edited span. The two signs are temporally aligned and
scale-normalized before the transplant, the full condition sequence is
re-rendered afterwards, and a candidate is accepted only if its joint-limit
or temporal-jump violation rate is at most $0.06$
(Appendix~\ref{app:implementation}). To quantify what this filter achieves,
we measure the peak wrist and fingertip acceleration within $\pm4$ frames of
the edit boundary, normalized by hand-box size, and report it relative to
unedited real isolated-sign clips evaluated at the same window positions.

\begin{table}[!ht]
  \centering
  \scriptsize
  \setlength{\tabcolsep}{2.5pt}
  \begin{tabular}{lrr}
    \toprule
    & Median & 95th-percentile\\
    Sequences & ratio & ratio\\
    \midrule
    Unedited real isolated signs & 1.00 & 1.00\\
    Accepted counterfactual conditions (7{,}601) & 1.05 & 1.06\\
    Candidates rejected by the kinematic rule & 2.16 & 4.86\\
    \bottomrule
  \end{tabular}
  \caption{Peak boundary acceleration of counterfactual conditions relative
  to unedited real isolated signs.}
  \label{tab:continuity}
\end{table}

Accepted edits have boundary acceleration close to real clips at both the
median and the 95th percentile; rejected candidates have higher values on
both statistics. Downstream, hand flicker on How2Sign is 0.012
before Stage~2 and 0.0119 after it. On the same pair pool,
vanilla Diffusion-DPO worsens FVD ($\stageonefvd\to310$) whereas Sign-DPO
improves it ($\stageonefvd\to272$; Table~\ref{tab:ablation_c3}).

\subsection{Minimal-pair protocol}
\label{app:mp_protocol}

Minimal-pair accuracy is computed with the frozen SIGNET judge
\citep{signet2026}, which is separate from the training verifier (Uni-Sign)
and is never used in training. Each test pair contains two generated videos
with distinct target glosses. A pair counts as correct only when SIGNET
assigns both videos to their respective target glosses; accuracy is the
fraction of test pairs satisfying this criterion. The test gloss contrasts
are disjoint from the 915 contrasts used in Stage~2. Under this pair-level
criterion, Stage~1 scores 0.63 and Sign-DPO scores 0.79
(Table~\ref{tab:main_ablation}), evaluating discrimination on contrasts
unseen during preference training.

%% file: sections/appendix_statements.tex
\section{Reproducibility and AI Use Statements}
\label{app:statements}

\paragraph{Reproducibility.}
The appendix documents data splits, preprocessing, model configuration,
training objectives, evaluation metrics, and statistical procedures. Subject to
dataset licenses, we will release source code, configuration files, evaluation
manifests, and random seeds required to reproduce the experiments, together
with the identity-swapped videos generated for all three benchmarks and the
synthetic reference identities
(Appendix~\ref{app:release}).

\paragraph{AI use.}
Large language models were used only to assist with literature search and to
polish the writing. GPT Image 2 generated the synthetic reference identities as
part of the evaluation protocol (Appendix~\ref{app:data}). The authors take
full responsibility for all content of the paper.